# Mobformer: A Spatiotemporal Mobility Behavior-Guided Transformer for Shared Bike Status Identification Using GPS Trajectories and Trip Records

Yin Huang [a], Yongqi Dong [b,*], Youhua Tang [a], Zhiyuan Liu [c]

*[a] School of Transportation and Logistics, Southwest Jiaotong University, Chengdu, 610032, China*
*Email: huangyin@my.swjtu.edu.cn; tyhctt@swjtu.cn*
*[b] RWTH Aachen University, Aachen, 52074, Germany*
*Email: yongqi.dong@rwth-aachen.de*
*[c] Jiangsu Key Laboratory of Urban ITS, School of Transportation, Southeast University, China*
*Email: zhiyuanl@seu.edu.cn*

## Abstract

The rapid expansion of Dockless Bike-Sharing Systems (DBSS) has greatly improved urban last-mile connectivity, yet large-scale deployments face growing challenges in fleet maintenance and service reliability, creating a need for accurate shared bike status identification. Existing approaches often rely on aggregated representations that obscure dynamic behavioral patterns or inadequately capture how movement relates to actual usage and spatiotemporal context. Class imbalance and the limited availability of faulty training samples further complicate reliable status identification. To address these limitations, this paper proposes Mobformer, a spatiotemporal mobility behavior-guided Transformer using GPS trajectories and trip records. Its core innovation is to interpret movement through usage context, recognizing that similar movement patterns may have different implications for bike condition under different usage circumstances. A movement-usage interaction encoding module generates dynamic convolution kernels from local usage patterns to aggregate displacement and elapsed-time features into behavior representations. Within the encoder, self-attention captures dependencies among behavior observations, while cross-attention uses the updated behavior representations as queries to integrate separately encoded and fused spatial and temporal context. Padding masks exclude artificial observations from representation learning and aggregation, and class-weighted training accounts for unequal class frequencies. Comprehensive experiments on a real-world dataset of 42,000 shared bikes (including 3,600 faulty bikes) from Chengdu, China, show that Mobformer achieves a favorable precision-recall balance compared with the evaluated machine learning and deep learning baselines, with an accuracy of 97.9%, precision of 86.6%, recall of 89.8%, F1-score of 88.1%, and the area under the precision-recall curve (PR-AUC) of 93.6%. Extensive ablation studies and analyses further validate the effectiveness of each core component and its superior performance in scenarios with sparse faulty samples, highlighting Mobformer’s strong potential in capturing complex anomalous behaviors in bike-sharing systems.

## 1. Introduction

Dockless Bike-Sharing Systems (DBSS) have become an important component of urban transportation by providing flexible pick-up and drop-off options and improving last-mile connectivity (Dong et al., 2018; Shui and Szeto, 2020; Si et al., 2020). To enhance bike accessibility, operators have deployed large fleets across urban areas, placing greater demands on inspection and maintenance (Chen et al., 2022; Huang et al., 2023; Li et al., 2022; Wang and Szeto, 2018; Zheng et al., 2024). As illustrated in Figure 1(a), the size and spatial dispersion of these fleets make regular inspection of individual bikes difficult. Even after inspection or repair, continued use can cause wear, and new faults may develop and remain undetected between inspections (Fan et al., 2025; Kaspi et al., 2017; Zhang et al., 2022). If left undetected, these faults can reduce effective service capacity and potentially pose safety risks to users (Chen et al., 2024; Du et al., 2020; He and Wang, 2023). As illustrated in Figure 1(b), the accumulation of faulty bikes can also occupy public space and increase collection and maintenance costs. Reliable bike status identification is therefore essential for prioritizing inspections and maintenance.

[*] Corresponding author: Yongqi Dong (yongqi.dong@rwth-aachen.de)

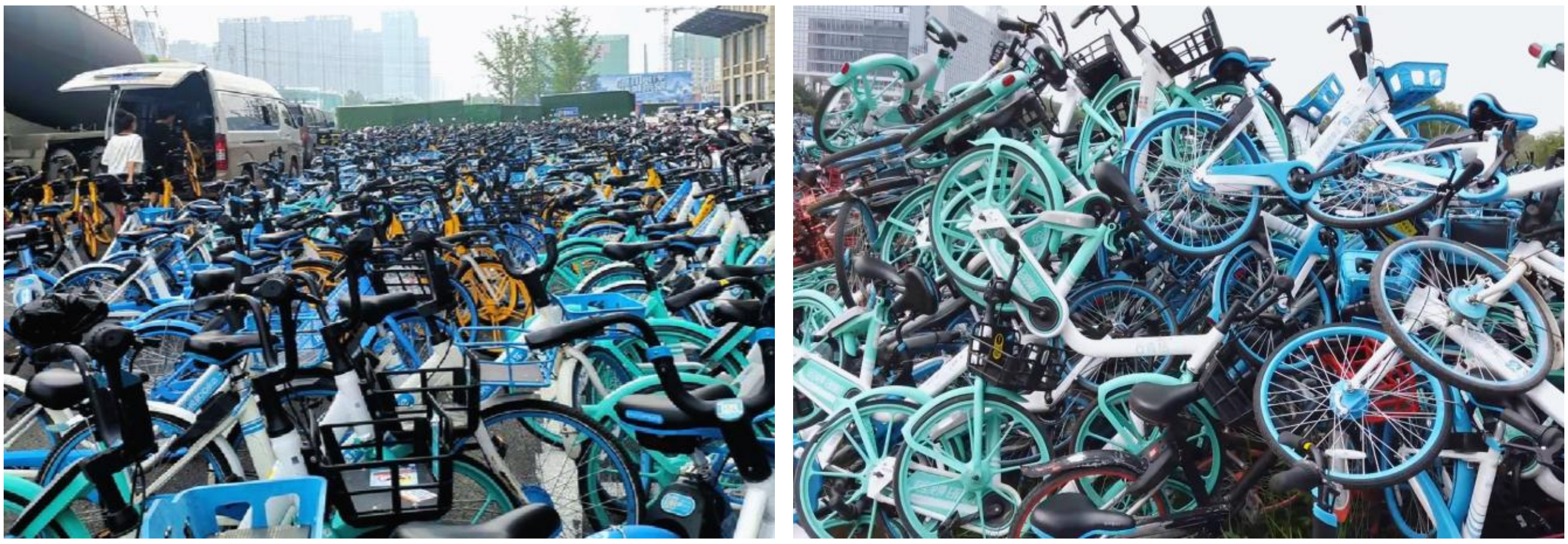

(a) (b)

**Figure 1.** Operational Challenges in a Dockless Bike-Sharing System: (a) large numbers of bikes requiring manual inspection, redistribution, and maintenance; (b) faulty bikes piled up in urban public areas.

Routinely collected trip records provide a means of identifying potentially faulty bikes between inspections. Most existing studies on shared bike status identification rely primarily on these records, sometimes supplemented by maintenance records. Statistical models establish probabilistic or functional relationships between observed bike activity and bike condition (Kaspi et al., 2016; Pal, 2017; Zhou et al., 2024). Conventional Machine Learning (ML) methods further characterize usage profiles and identify atypical patterns in operational records (Alhussam et al., 2024; Delassus et al., 2016; Zhou et al., 2023a, 2023b). Nevertheless, trip records typically contain trip start and end times and origin and destination coordinates, providing limited information on bike movement during and between trips. Aggregating these records into operational indicators may further obscure fine-grained spatial and temporal variations in bike activity.

With advances in Deep Learning (DL) for transportation anomaly detection (Dong et al., 2025b, 2025a, 2022; Hu et al., 2025), GPS trajectories enable the modeling of bike movement at a finer scale. For example, Huang et al. (2025) investigated shared bike status identification using a self-supervised Transformer that learns representations from GPS trajectories and trip records through masked feature reconstruction. It interpolates irregular GPS observations onto a regular time grid, potentially introducing redundant observations and obscuring variations in the original observation intervals. Although related trajectory-learning models capture fine-grained movement patterns and spatiotemporal dependencies from GPS observations (Liang et al., 2022; Liu et al., 2019; Qin et al., 2025), they primarily address trajectory-level classification or prediction. For bike-level status identification, the potential benefits of explicitly modeling the relationship between movement and usage state remain insufficiently explored.

Shared bike status identification from GPS trajectories and trip records presents three key methodological challenges. First, similar displacement and elapsed-time patterns may reflect different operational behaviors depending on whether a bike is in use or idle. The relevance of these behaviors to bike condition may also vary across locations and times. Capturing these relationships involves modeling local movement-usage interactions and integrating the resulting behavioral information with spatial and temporal context across a bike’s operational history. Second, operational records are irregularly sampled, and the resulting sequences vary substantially in length. Sequence order alone does not capture the elapsed time between observations, while truncation may discard informative records and padding introduces artificial observations that require appropriate masking. Third, faulty bikes account for a relatively small proportion of labeled samples. This imbalance may bias models toward the non-faulty majority, resulting in high overall accuracy despite a poor fault detection recall rate. Limited availability of faulty training samples may further constrain the learning of patterns associated with faulty bikes.

To address these challenges, this paper proposes a spatiotemporal **Mo**bility **B**ehavior-Guided **Transformer** (Mobformer) for shared bike status identification. We first analyze differences and overlap in usage patterns and spatiotemporal characteristics between non-faulty and faulty bikes using GPS trajectories and trip records from Chengdu, China. These findings motivate modeling bike movement in relation to usage state. Mobformer employs movement-usage interaction encoding to generate dynamic convolution kernels from local usage patterns and aggregate displacement and elapsed-time features into behavior representations. Within the encoder, self-attention captures dependencies among behavior observations, while behavior-guided cross-attention integrates spatial and temporal context. Padding masks exclude padded positions from representation learning and aggregation, and class-weighted training addresses class imbalance. We systematically compare the performance of Mobformer against a comprehensive set of baselines, including traditional ML algorithms (e.g., Support Vector Machine (SVM), Random Forest (RF)), recurrent neural networks (e.g., Gated Recurrent Unit (GRU), Long Short-Term Memory (LSTM)), spatiotemporal neural networks (e.g., spatiotemporal GRU (STGRU), spatiotemporal gated network (STGN)), and other Transformer-based models (e.g., vanilla Transformer, Trajformer (Liang et al., 2022)). The results show that Mobformer consistently outperforms the evaluated baselines in F1-score and the area under the precision-recall curve (PR-AUC), even with fewer faulty training samples. Data-source comparisons and ablation studies further demonstrate the benefits of data fusion and the contributions of key model components, respectively.

The main contributions of this paper are summarized as follows:

- We characterize differences and overlap in the usage and movement patterns of faulty and non-faulty bikes, highlighting the limitations of individual operational indicators and the potential value of jointly modeling movement, usage state, and spatiotemporal context.

- We develop Mobformer, which explicitly models local movement-usage interactions through usage-conditioned dynamic convolution and uses the resulting behavior representations to guide the integration of spatial and temporal context through cross-attention.

- We evaluate Mobformer against eight baseline models and examine the contributions of different data sources and model components. Identification performance under increasing class imbalance is further assessed by systematically reducing the number of faulty training samples.

The remainder of this paper is organized as follows. Section 2 reviews related studies and identifies the research gaps. Section 3 formulates the shared bike status identification problem and presents an exploratory analysis of the operational data. Section 4 introduces the proposed Mobformer framework. Section 5 evaluates its identification performance, examines the contributions of its key components, and investigates its performance under varying levels of class imbalance. Finally, Section 6 summarizes the findings, discusses the study limitations, and outlines future research directions.

# 2. Related Work

This section first reviews studies on bike-sharing maintenance and emphasizes the need for reliable bike status information in maintenance decisions. It then examines methods for identifying shared bike status and related trajectory-learning approaches and finally identifies the research gaps that motivate this study.

## 2.1. Maintenance of Bike-Sharing Systems

Faulty bikes reduce fleet availability and increase maintenance costs in bike-sharing systems (Kaspi et al., 2017). Maintenance research has consequently examined how information acquisition, bike collection, fleet rebalancing, and repair logistics can be coordinated within large-scale operations. User-oriented studies have explored reporting, incentive, and participatory-repair mechanisms through which users can communicate bike-condition information and contribute to maintenance activities (Caggiani et al., 2019; Mendonça et al., 2026; Si et al., 2020). Fault-aware rebalancing studies jointly consider the redistribution of non-faulty bikes and the retrieval of faulty units, as both activities compete for service vehicles, personnel, and operational time. Corresponding formulations have progressed from static planning to dynamic decision settings in which fleet conditions and maintenance demand evolve over time (Cai et al., 2022; Du et al., 2020; Usama et al., 2020;

Wang and Szeto, 2018). Collection-routing and reverse-logistics studies further address the spatial dispersion of faulty bikes by coordinating manual gathering, transportation, maintenance-facility allocation, and uncertain bike-return flows (He and Wang, 2023; Huang et al., 2023).

Across these maintenance activities, effective decision-making depends on reliable information about the condition of individual bikes. User reports may be incomplete, subjective, or delayed, while inspecting large fleets manually is costly and labor-intensive. Moreover, rebalancing, collection-routing, and reverse-logistics models often assume that the identities and locations of faulty bikes are known, with limited attention to how this information is obtained. Identifying potentially faulty bikes from routinely collected operational data can therefore provide a basis for targeted inspection and maintenance.

## 2.2. Bike Status Identification Methods

A central question in shared bike status identification is how to infer the condition of individual bikes from routine operational records. Early statistical modeling (SM) approaches infer bike condition by relating observed trip activity to bike usability or failure occurrence. Bayesian approaches estimate bike usability from trip records (Kaspi et al., 2016; Zhou et al., 2024), while Poisson regression relates failure occurrence to operational behavior using trip and maintenance records (Pal, 2017). However, their ability to capture complex operational patterns may be constrained by assumptions about the relationship between bike activity and condition.

Conventional ML methods identify potentially faulty bikes by extracting usage features and detecting atypical activity patterns. Delassus et al. (2016) applied K-means clustering to features extracted from Citi Bike trip records to identify potentially faulty bikes, while Zhou et al. (2023a) used functional principal component analysis (FPCA) to assess bike availability from atypical trip patterns. Alhussam et al. (2024) employed a hidden Markov model (HMM) to track changes in latent bike states over time. Zhou et al. (2023b) combined Q-learning with PageRank to identify unusable bikes and assess station-level serviceability. However, features such as trip counts and idle duration provide limited information on the sequence and timing of individual movement observations.

Moving beyond aggregated features, DL models can capture dependencies among sequential observations and have been applied to anomaly and fault detection in transportation (Dong et al., 2025b, 2025a, 2022; Hu et al., 2025). Huang et al. (2025) proposed SSTransformer, a self-supervised Transformer that combines masked feature reconstruction with linear probing for bike status identification using GPS trajectories and trip records. However, interpolation onto a regular time grid makes the original observation intervals less explicit and may increase data redundancy and processing costs during prolonged stationary periods. Beyond bike status identification, trajectory-learning studies have explored how to capture spatiotemporal dependencies in GPS sequences (Dabiri et al., 2020; Graser et al., 2025; Huang et al., 2021; Qin et al., 2025; Zeng et al., 2023). For trajectory classification, the spatiotemporal GRU (STGRU) jointly models spatial features and temporal dependencies (Liu et al., 2019), while Trajformer combines self-attention with spatial representations (Liang et al., 2022). While these models focus on individual trajectories, bike-level status identification draws on a broader range of operational observations spanning multiple in-use and idle periods.

## 2.3. Summary

As summarized in Table 1, existing bike status identification methods and related trajectory-learning models differ in data granularity and level of analysis. Conventional methods typically infer bike condition by aggregating trip records into indicators such as trip counts and idle duration. Huang et al. (2025) extended this line of research by combining GPS trajectories with trip records to identify bike status from finer-grained operational sequences. Related trajectory-learning studies have demonstrated the potential of GPS sequences for capturing movement patterns and spatiotemporal dependencies, primarily in trajectory-level classification and prediction. These advances have broadened the use of fine-grained operational data, but how movement observations relate to bike usage states remains less explored in bike status identification.

GPS observations describe changes in bike location over time, while trip records distinguish between in-use and idle periods. Similar displacement and elapsed-time patterns may reflect different operational behaviors depending on the corresponding usage state. Modeling this relationship may therefore provide information about bike condition beyond that captured by movement features alone. However, the bike-level methods summarized in Table 1 do not explicitly model movement-usage interactions. Whether such interactions can further inform the integration of spatial and temporal context across a bike’s operational history remains unclear. Despite the relatively low proportion of faulty bikes, the reviewed studies have not systematically examined how controlled reductions in faulty training samples affect identification performance. These considerations motivate this study to investigate whether jointly modeling movement-usage interactions and spatiotemporal context in irregular operational records improves bike status identification, especially when faulty training samples are limited.

**Table 1.** Comparison of shared bike status identification methods and related trajectory modeling approaches.

| Study | Category | Algorithm | Analysis level | Input Data | Spatial Modeling | Temporal Modeling | Movement-Usage Interaction | Imbalance evaluation |
|---|---|---|---|---|---|---|---|---|
| Kaspi et al., (2016) | SM | Bayesian inference | Bike | Trip | — | — | — | — |
| Zhou et al., (2024) | SM | Extended Bayesian model | Bike | Trip | — | — | — | — |
| Pal (2017) | SM | Poisson regression | Bike | Trip + Maintenance | — | — | — | N/A |
| Delassus et al., (2016) | ML | K-means + outlier detection | Bike | Trip + Maintenance | — | — | — | — |
| Zhou et al., (2023a) | ML | FPCA + K-means | Bike | Trip | — | — | — | — |
| Alhussam et al., (2024) | ML | Gaussian HMM | Bike | Trip | — | ✓ | — | — |
| Zhou et al., (2023b) | ML | Q-learning + PageRank | Bike | Trip | — | — | — | — |
| Huang et al., (2025) | DL | Self-Supervised Transformer | Bike | GPS + Trip | — | ✓ | — | — |
| Liu et al., (2019) | DL | STGRU | Trajectory | GPS | ✓ | ✓ | — | N/A |
| Liang et al., (2022) | DL | Trajformer | Trajectory | GPS | ✓ | ✓ | — | N/A |
| Ours | DL | Mobformer | Bike | GPS + Trip | ✓ | ✓ | ✓ | ✓ |

*Note: SM, ML, and DL denote statistical modeling, machine learning, and deep learning, respectively. ✓ indicates a dedicated mechanism for modeling the specified relationship; — indicates that such a mechanism or evaluation is not included within the defined scope. Movement-Usage Interaction refers to explicit modeling of movement in relation to in-use/idle states. Imbalance evaluation refers to controlled changes in the number or proportion of faulty training samples. N/A indicates that this evaluation is not applicable to the original task.*

# 3. Preliminaries

## 3.1. Problem Formulation

Shared bike status identification is formulated as a bike-level binary classification task using GPS trajectories and trip records. The processed inputs are represented as $X = [X_1, X_2, \ldots, X_N] \in \mathbb{R}^{N \times L \times D_{in}}$, where $N$ denotes the number of bikes, $L$ is the input sequence length, and $D_{\text{in}}$ is the input feature dimension. Each sequence $X_{\text{n}}$ represents the operational history of bike $n$. Each observation includes movement, usage, location, and temporal context information derived from GPS trajectories and trip records. The corresponding status labels are denoted by $y = [y_1, y_2, \ldots, y_N]^{\top} \in \{0,1\}^N$, where

$$y_n = \begin{cases} 0, & \text{non-faulty,} \\ 1, & \text{faulty.} \end{cases} \tag{1}$$

The task is to learn a mapping from the observed operational histories to bike status predictions, expressed as:

$$\hat{y} = \phi(X; \Theta), \tag{2}$$

where $\phi$ denotes the classification mapping, $\Theta$ denotes the learnable model parameters, and $\hat{y}$ contains the predicted status labels for the $N$ bikes.

**Table 2.** Summary of bikes and operational records by bike status.

| Statistic | Non-faulty bikes | Faulty bikes | Total |
| --- | --- | --- | --- |
| Number of bikes | 38,400 | 3,600 | 42,000 |
| Proportion of bikes | 91.43% | 8.57% | 100% |
| Number of GPS records | 20,560,706 | 1,850,760 | 22,411,466 |
| Number of trip records | 6,036,061 | 474,916 | 6,510,977 |
| Number of fused records | 23,438,635 | 2,071,881 | 25,510,516 |

## 3.2. Exploratory Analysis of Bike Data

This study uses GPS trajectories and trip records collected from a bike-sharing system in Chengdu, Sichuan Province, China, during September 1–14, 2021. The dataset comprises 42,000 bikes, including 38,400 labeled as non-faulty and 3,600 labeled as faulty, as summarized in Table 2. Trip records contain bike IDs, trip start and end timestamps, and origin and destination coordinates, while GPS records provide timestamped location observations. As illustrated in Figure 2, the two data sources are integrated using bike ID and timestamp to construct bike-level operational histories. GPS observations track bike locations over time, while trip start and end times identify in-use and idle periods. Integrating these records associates displacement and elapsed time between consecutive observations with the corresponding usage state. The following exploratory analysis examines differences and overlap between non-faulty and faulty bikes in their spatial distributions, usage patterns, and spatiotemporal characteristics.

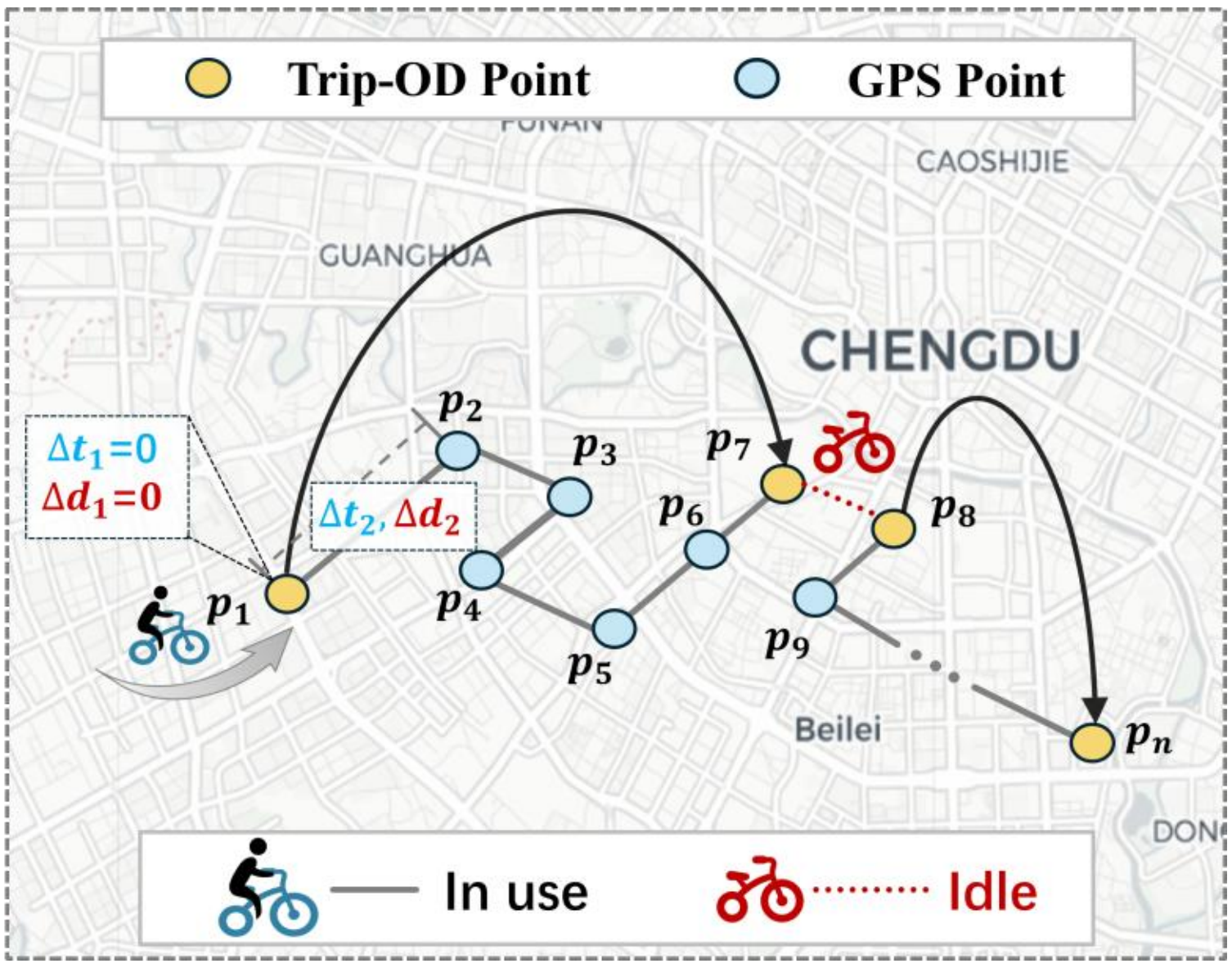

**Figure 2.** Integration of GPS observations and trip records into bike operational histories.

### 3.2.1. Spatial Distribution of Bike Locations

Figure 3 presents the spatial density of non-faulty and faulty bikes based on their first recorded GPS locations. Both classes are concentrated in the central part of the study area, with more dispersed clusters toward the periphery. Their main areas of concentration largely overlap, indicating that faulty and non-faulty bikes share similar geographical distributions. Local differences are apparent, however, with more prominent clusters of non-faulty bikes along the southern periphery. Non-faulty bikes have substantially higher density values, consistent with their much larger share of the dataset. Despite these differences, neither class occupies a clearly distinct geographical area, suggesting that the GPS-recorded location alone may be insufficient to distinguish faulty from non-faulty bikes. Spatial information can therefore provide context for status identification but needs to be considered alongside how bikes move and are used within these areas. This motivates examining usage intensity and temporal activity patterns to identify behavioral differences that are not apparent from spatial distributions alone.

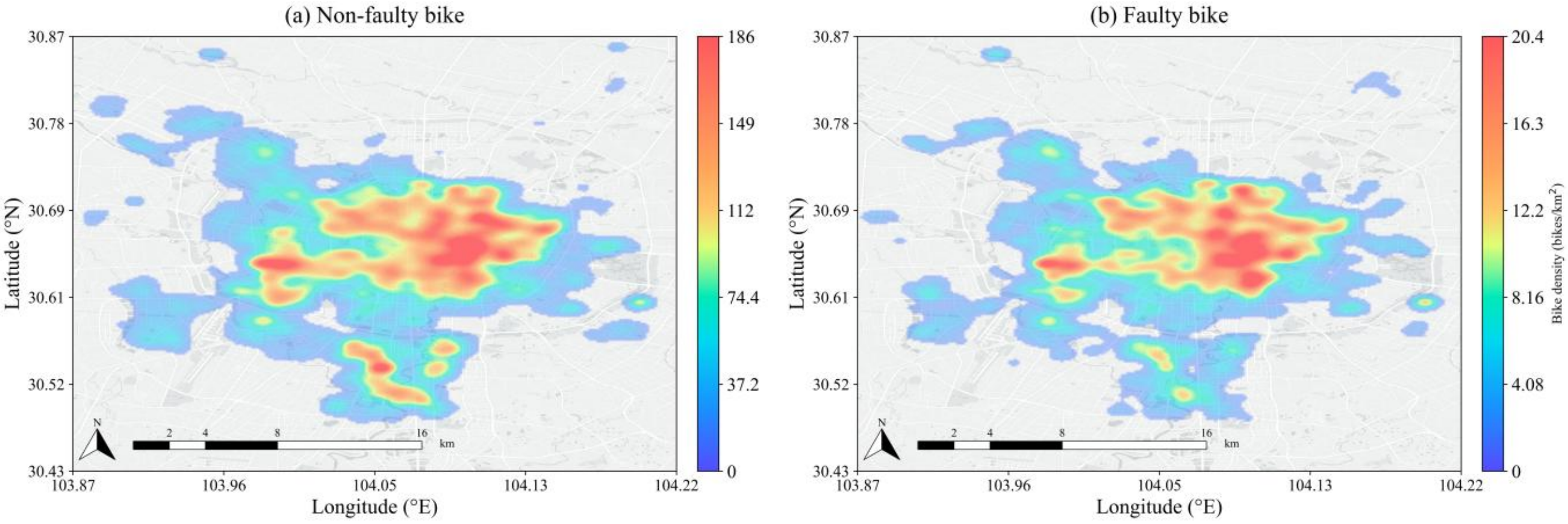

**Figure 3.** Spatial distribution of first-observed bike locations by status.

*Note: Density is expressed in bikes/$km^2$, with separate color scales for the two classes.*

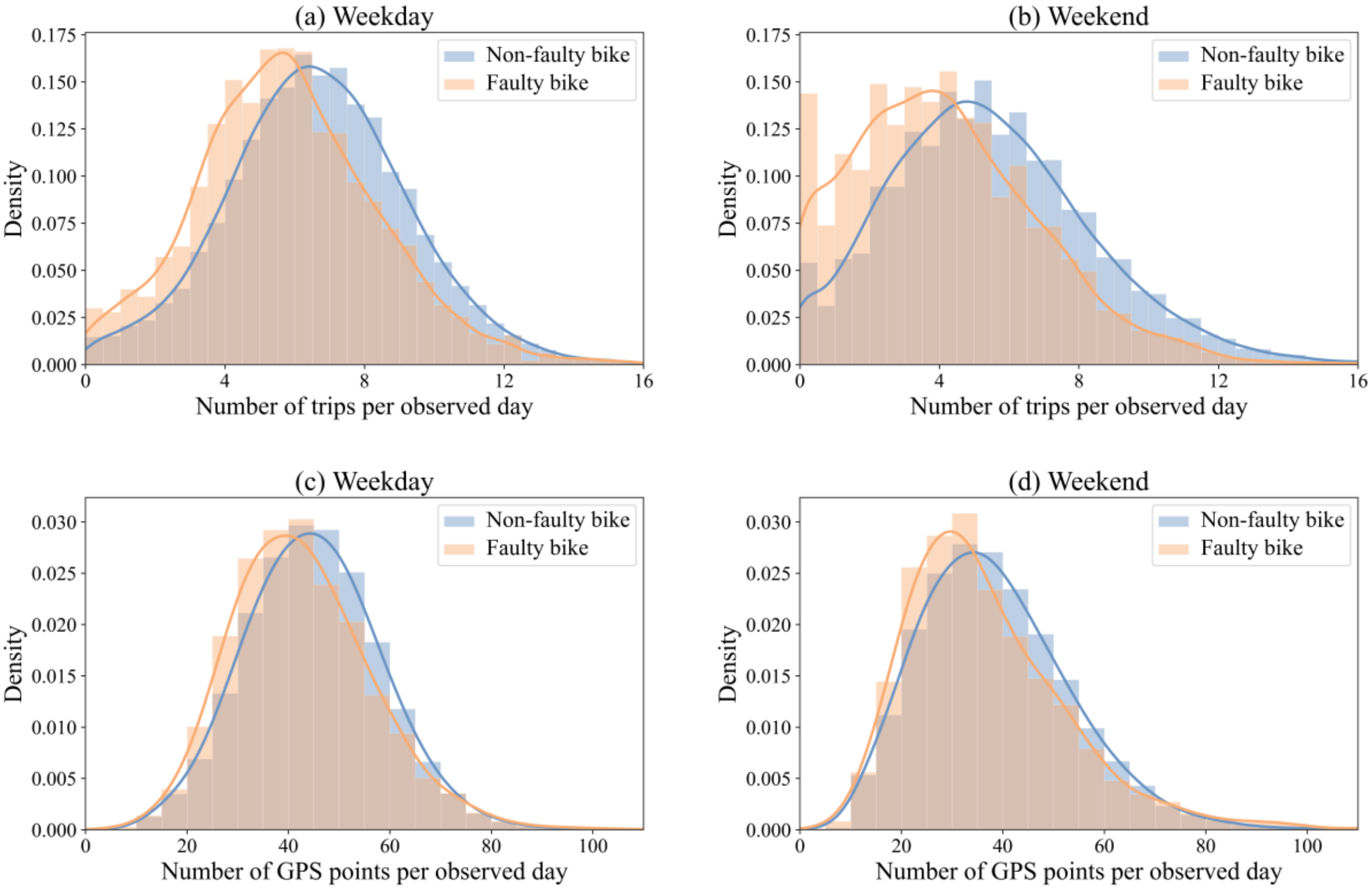

**Figure 4.** Distributions of daily trip counts and GPS record counts by bike status and day type.

### 3.2.2. Daily Usage Intensity and GPS Record Availability

Figure 4 compares the distributions of daily trip counts and GPS record counts for non-faulty and faulty bikes on weekdays and weekends. As shown in Figures 4(a) and 4(b), non-faulty bikes generally exhibit higher daily trip counts, whereas faulty bikes are more concentrated at lower usage levels. Both classes exhibit lower modal trip counts on weekends, indicating that usage intensity varies with both bike status and day type. Figures 4(c) and 4(d) reveal less pronounced differences in daily GPS record counts. Although the distributions for non-faulty bikes peak at slightly higher values, they largely overlap with those for faulty bikes. A shift toward fewer daily GPS observations is also evident on weekends for both classes. The more pronounced differences in daily trip counts suggest that usage intensity is more closely associated with bike status than GPS record availability.

### 3.2.3. Intraday Ridership Patterns

To examine how usage intensity varies throughout the day, Figure 5 compares the distributions of mean trip counts per bike across two-hour intervals on weekdays and weekends. Weekday usage exhibits pronounced morning and evening peaks during 08:00–10:00 and 18:00–20:00, whereas weekend usage is more evenly distributed throughout the day and evening. Non-faulty bikes generally have higher median trip counts during active periods, while both classes exhibit similarly low usage overnight. The differences in usage intensity between the two classes thus vary with both time of day and day type. These temporal variations indicate that daily aggregate counts do not fully capture the differences in usage patterns associated with bike status.

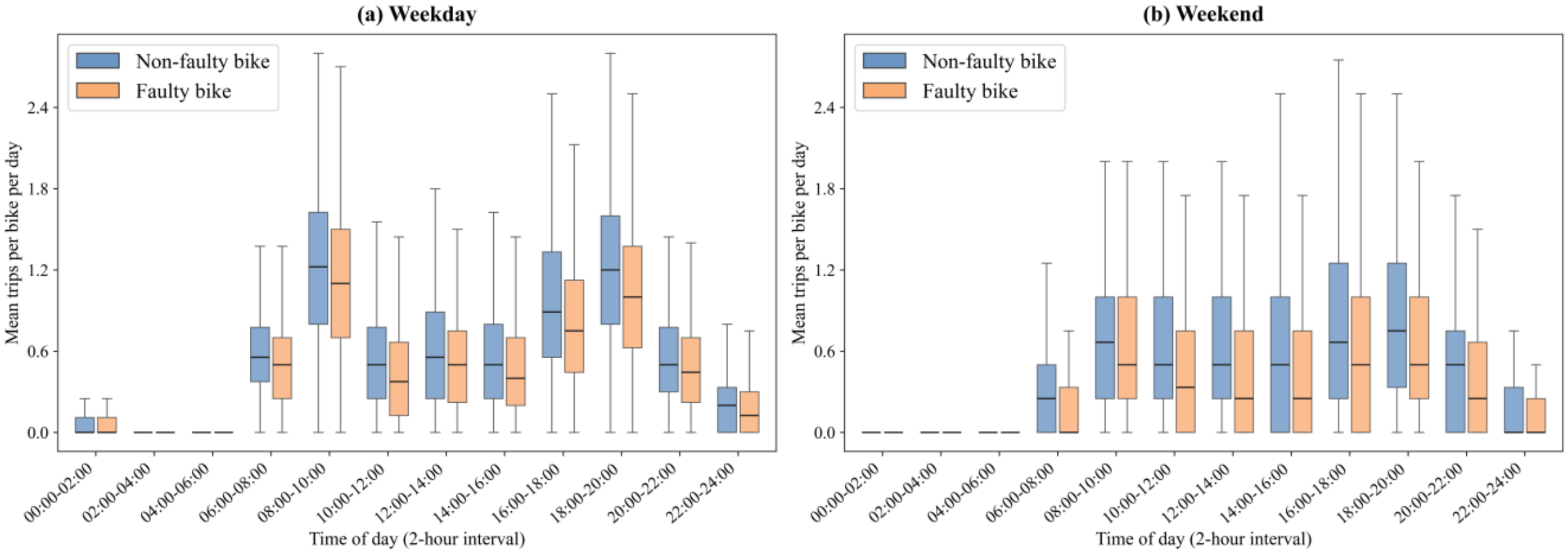

**Figure 5.** Distributions of mean trip counts per bike across two-hour intervals on weekdays (a) and weekends (b).

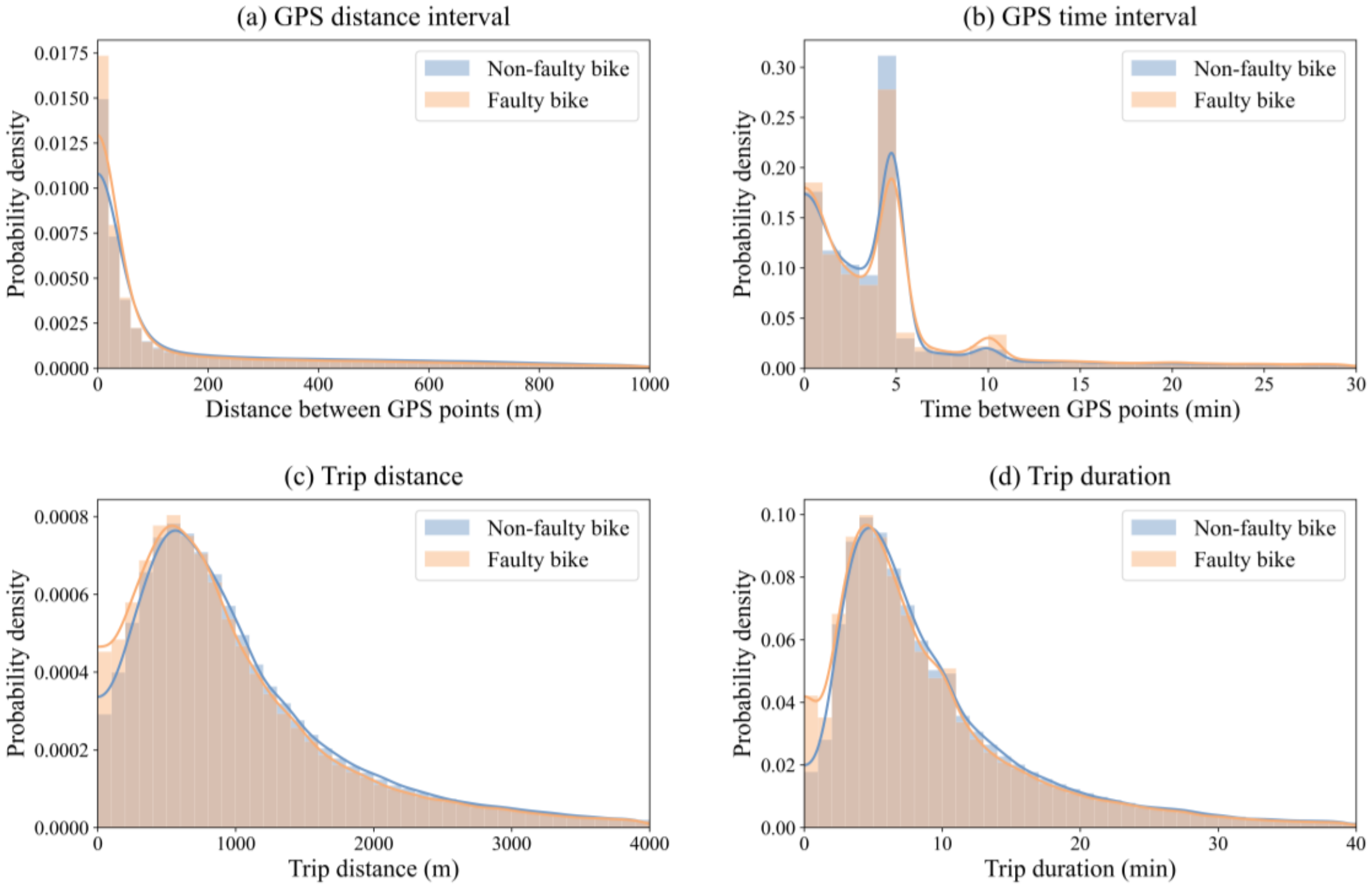

**Figure 6.** Distributions of GPS observation intervals and trip characteristics: (a) displacement between consecutive GPS observations; (b) GPS observation time gaps; (c) trip origin-destination distances; and (d) trip durations.

### 3.2.4. Spatial and Temporal Characteristics of GPS and Trip Records

To characterize bike movement at a finer scale, Figure 6 compares the spatial and temporal distributions of GPS observations and trip records. Figures 6(a) and 6(c) show that displacement between consecutive GPS observations is concentrated near zero, whereas trip origin-destination distances exhibit a broader distribution, with a peak at several hundred meters and a long right tail. As shown in Figures 6(b) and 6(d), GPS observation intervals are concentrated around five minutes, with a secondary peak near ten minutes, while trip durations peak at approximately five to seven minutes and follow a broader distribution. Despite the similarity in their dominant time scales, GPS intervals describe the spacing between successive location observations, whereas trip durations measure the length of individual usage events. For all four measures, differences between faulty and non-faulty bikes are relatively small and occur mainly near the distribution peaks and tails.

The exploratory analysis reveals differences in spatial distributions, usage intensity, and spatiotemporal characteristics between non-faulty and faulty bikes. However, substantial overlap in individual indicators limits their ability to distinguish between the two classes. Moreover, variations in usage intensity depend on temporal context, while GPS observations and trip records capture complementary aspects of bike movement and usage. These findings motivate jointly modeling displacement, elapsed time, and usage state while accounting for spatial and temporal dependencies across bike operational histories.

# 4. Methodology

## 4.1. Overall Framework

Figure 7 presents the overall architecture of Mobformer, which follows a behavior-guided representation learning strategy for shared bike status identification. The framework integrates GPS trajectories and trip records to characterize bike operational histories through complementary behavioral and spatiotemporal information. The movement-usage interaction (MUI) module generates dynamic convolution kernels from local usage patterns to aggregate displacement and elapsed-time features. For example, two bikes may exhibit similarly small displacements over comparable time intervals. One may remain parked throughout an idle period, while the other may temporarily stop during an ongoing trip. By considering the usage states of neighboring observations, MUI can assign different aggregation weights to similar movement features under these two circumstances.

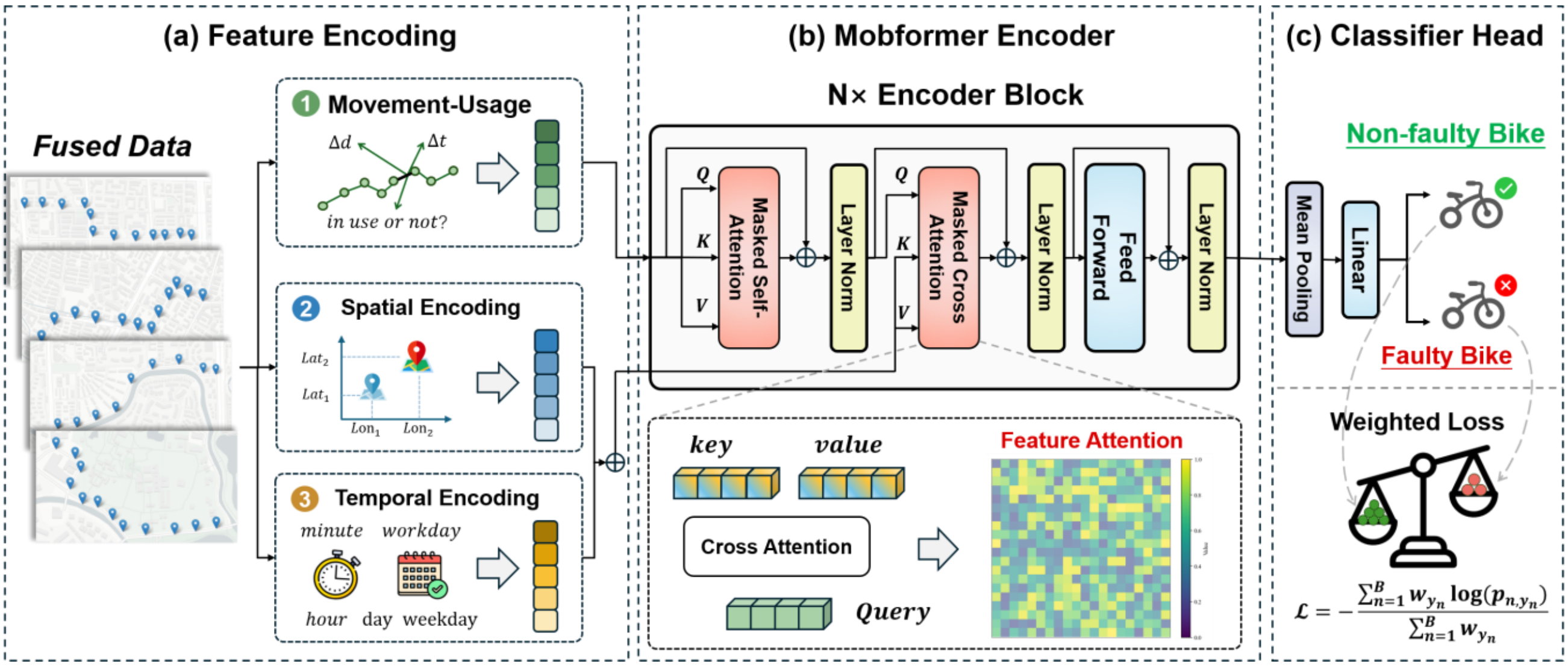

**Figure 7.** Overall framework of the proposed spatiotemporal mobility behavior-guided Transformer (Mobformer).

In parallel with behavior encoding, spatial and temporal features are encoded separately and fused through a multilayer perceptron (MLP) to construct observation-level spatiotemporal representations. The behavior representations generated by MUI are then processed by stacked Mobformer encoder blocks, where masked self-attention captures dependencies across observations. Subsequently, cross-attention uses the updated behavior representations as queries and the fused spatiotemporal representations as keys and values, enabling mobility behavior to guide the integration of contextual information across the operational history. Finally, masked mean pooling aggregates the encoded sequence into a bike-level representation for status classification, while class-weighted cross-entropy addresses the imbalance between faulty and non-faulty training samples.

## 4.2. Spatiotemporal Feature Encoding

### 4.2.1. Movement-Usage Interaction Encoding

Inspired by the dynamic kernel generation mechanism in Trajformer’s continuous point embedding (Liang et al., 2022), MUI uses the persistence and transitions of local usage states to determine the aggregation weights for displacement and elapsed-time features.

Let $u_{\mathrm{i}}$ denote the usage state (in use or idle) at observation $i$. For each position $i$, we construct a local usage matrix $U_i$ using a centered sliding window of size $k = 2r + 1$. Each row pairs the usage state at a position within the window with its preceding state:

$$U_i = \begin{bmatrix} u_{i-r-1} & u_{i-r} \\ u_{i-r} & u_{i-r+1} \\ \vdots & \vdots \\ u_{i+r-1} & u_{i+r} \end{bmatrix} \in \mathbb{R}^{k \times 2}. \tag{3}$$

The local usage matrix $U_i$ is flattened into a $2k$-dimensional vector and passed through an MLP to generate a dynamic convolution kernel $K_i \in \mathbb{R}^{k \times 2}$:

$$K_i = \mathrm{Reshape}_{k \times 2}(\mathrm{MLP}_{\theta}(\mathrm{vec}(\mathrm{U}_i))). \tag{4}$$

The MLP parameters $\theta$ are shared across windows, while the generated kernels vary with local usage patterns. Each kernel contains separate aggregation weights for displacement and elapsed time at each position within the window.

Let $z_j = (\Delta d_j, \Delta t_j)$ denote the movement features at position $j$, where displacement $\Delta d_j$ and elapsed time $\Delta t_j$ are provided by preprocessing. MUI aggregates these features using the generated kernel and projects the result into a $D$-dimensional behavior representation:

$$h_i = W_m \left( \sum_{j=i-r}^{i+r} k_{ij} \odot z_j \right) + b_m, \tag{5}$$

where $k_{ij}$ denotes the aggregation weights associated with position $j$ in $K_i$, and $\odot$ denotes element-wise multiplication. The window size $k$ determines the extent of the local context. The learnable parameters $W_m \in \mathbb{R}^{D \times 2}$ and $b_m \in \mathbb{R}^D$ map the aggregated movement features into the hidden dimension $D$. The resulting sequence of behavior representations serves as the input to the Mobformer encoder.

### 4.2.2. Spatial Feature Encoding

The spatial pathway represents geographic locations using multi-scale sinusoidal encoding. Let $\mathrm{lon}_i$ and $\mathrm{lat}_i$ denote the longitude and latitude at observation $i$. We apply sine and cosine transformations to both coordinates at four spatial scales:

$$\gamma_s(\mathrm{lon}_i, \mathrm{lat}_i) = \left[ \sin\left(\frac{2\pi\,\mathrm{lon}_i}{\rho_s}\right), \cos\left(\frac{2\pi\,\mathrm{lon}_i}{\rho_s}\right), \sin\left(\frac{2\pi\,\mathrm{lat}_i}{\rho_s}\right), \cos\left(\frac{2\pi\,\mathrm{lat}_i}{\rho_s}\right) \right]^{\top}, \quad s = 1, \ldots, 4, \tag{6}$$

where $\rho_{\mathrm{s}}$ denotes the angular wavelength at scale $s$, expressed in the same units as longitude and latitude. Smaller wavelengths capture finer coordinate variations, while larger wavelengths represent broader spatial patterns. The features from all four scales are concatenated into a 16-dimensional vector and mapped to a $D$-dimensional spatial representation through an MLP followed by $\mathrm{LayerNorm}(\cdot)$:

$$s_i = \mathrm{LayerNorm}\left( \mathrm{MLP}_s \left( \mathrm{Concat}\left( \gamma_1(\mathrm{lon}_i, \mathrm{lat}_i), \ldots, \gamma_4(\mathrm{lon}_i, \mathrm{lat}_i) \right) \right) \right). \tag{7}$$

For each bike, the spatial representations $s_i \in \mathbb{R}^D$ are stacked in chronological order to form a sequence $[s_1, \ldots, \mathrm{s}_L]^{\top} \in \mathbb{R}^{L \times D}$, where $L$ denotes the input sequence length. Stacking these sequences across a batch of $B$ bikes yields the spatial feature tensor $S \in \mathbb{R}^{B \times L \times D}$. The spatial features are subsequently fused with the corresponding temporal features at each observation.

#### 4.2.3. Temporal Feature Encoding

We represent the temporal context of bike movement using four timestamp-derived attributes, including the minute of the hour, hour of the day, day of the week, and day type. The first three attributes are encoded using sine and cosine functions to preserve their cyclical structure and continuity across cycle boundaries. For each observation $i$, the cyclic representation of temporal attribute $f$ is defined as:

$$c_i^f = \left[\sin\left(\frac{2\pi x_i^f}{T_f}\right), \cos\left(\frac{2\pi x_i^f}{T_f}\right)\right]^\top, \tag{8}$$

where $x_i^{(f)}$ denotes the zero-based value of temporal attribute $f$ at observation $i$, and $T_f$ denotes the corresponding period. The periods for minute, hour, and day of the week are 60, 24, and 7, respectively.

Day type is represented by a binary indicator $w_i$, which equals 1 on weekdays and 0 on weekends. The three cyclic representations are concatenated with $w_i$ to form a seven-dimensional temporal feature vector:

$$c_i = \text{Concat}\left(c_i^{minute}, c_i^{hour}, c_i^{weekday}, w_i\right). \tag{9}$$

A learnable linear layer projects the concatenated features into a $D$-dimensional temporal representation:

$$t_i = W_t c_i + b_t, \tag{10}$$

where $W_t \in \mathbb{R}^{D \times 7}$ and $b_t \in \mathbb{R}^D$ are learnable parameters. Following the same stacking procedure as in spatial encoding, the temporal representations form a tensor $T \in \mathbb{R}^{B \times L \times D}$. This encoding captures temporal information at multiple granularities, complementing the elapsed-time features used in MUI.

### 4.3. Behavior-Guided Transformer Encoder

The encoder first captures dependencies among the local behavior representations generated by MUI through self-attention. Inspired by the use of cross-attention in TimeXer (Wang et al., 2024), this paper uses the updated behavior representations as queries and the fused spatiotemporal representations as keys and values. This design allows each behavior representation to aggregate relevant spatial and temporal information across the bike’s operational history.

Let $H^{(0)}$, $S$, and $T$ denote the behavior, spatial, and temporal representations obtained in Section 4.2, respectively, each with dimensions $B \times L \times D$. The spatial and temporal representations are concatenated along the feature dimension and fused through an MLP:

$$E_{st} = \text{MLP}_{\text{st}}(\text{Concat}(S, T)), \tag{11}$$

where the MLP projects the concatenated features from $2D$ to $D$ dimensions, yielding a fused spatiotemporal representation $E_{\text{st}} \in \mathbb{R}^{B \times L \times D}$.

In encoder block $b$, self-attention operates on the behavior sequence $H^{(b-1)}$. For each attention head $a \in \{1, \ldots, A\}$, the queries, keys, and values are obtained through separate linear projections:

$$\begin{aligned}
Q_{self,a}^{(b)} &= H^{(b-1)} W_{Q,self,a}^{(b)}, \\
K_{self,a}^{(b)} &= H^{(b-1)} W_{K,self,a}^{(b)}, \\
V_{self,a}^{(b)} &= H^{(b-1)} W_{V,self,a}^{(b)},
\end{aligned} \tag{12}$$

where $A$ denotes the number of attention heads, and each projection matrix has dimensions $D \times d_a$, with $d_a = D/A$. Bias terms in the attention projections are omitted for clarity. A padding mask is applied to the scaled dot products between queries and keys before softmax normalization:

$$A_{self,a}^{(b)} = \text{Softmax}\left(\frac{Q_{self,a}^{(b)}\left(K_{self,a}^{(b)}\right)^{\top}}{\sqrt{d_a}} + M\right)V_{self,a}^{(b)}. \tag{13}$$

Consequently, each valid query can attend to all valid observations, while padded keys receive zero attention weight. The outputs of all attention heads are concatenated and linearly projected, followed by a residual connection and layer normalization:

$$\widehat{H}^{(b)} = \text{LayerNorm}\left(H^{(b-1)} + \text{Concat}\left(A_{self,1}^{(b)}, \ldots, A_{self,A}^{(b)}\right)W_{O,self}^{(b)}\right), \tag{14}$$

where $W_{\text{O,self}}^{(b)} \in \mathbb{R}^{D \times D}$ is the output projection matrix. The resulting representations incorporate dependencies among local movement behaviors across the operational history.

Cross-attention then uses the updated behavior sequence to retrieve relevant spatial and temporal context. The queries are obtained from the updated behavior representations, while the keys and values are obtained through separate learnable linear transformations of the fused spatiotemporal representation:

$$\begin{gathered} Q_{cross,a}^{(b)} = \widehat{H}^{(b)}W_{Q,cross,a}^{(b)}, \\ K_{cross,a}^{(b)} = E_{st}W_{K,cross,a}^{(b)}, \\ V_{cross,a}^{(b)} = E_{st}W_{V,cross,a}^{(b)}. \end{gathered} \tag{15}$$

The resulting attention weights determine how contextual observations contribute to each behavior representation:

$$A_{cross,a}^{(b)} = \text{Softmax}\left(\frac{Q_{cross,a}^{(b)}\left(K_{cross,a}^{(b)}\right)^{\top}}{\sqrt{d_a}} + M\right)V_{cross,a}^{(b)}. \tag{16}$$

The same padding mask is applied because the behavior and spatiotemporal sequences share the same observation positions. Using behavior representations as queries allows movement-usage patterns to guide the selection and aggregation of spatiotemporal context. The multi-head outputs are combined with the updated behavior sequence through a residual connection and layer normalization:

$$\widetilde{H}^{(b)} = \text{LayerNorm}\left(\widehat{H}^{(b)} + \text{Concat}\left(A_{cross,1}^{(b)}, \ldots, A_{cross,A}^{(b)}\right)W_{O,cross}^{(b)}\right). \tag{17}$$

Finally, a position-wise feed-forward network transforms the context-enriched representations:

$$H^{(b)} = \text{LayerNorm}\left(\widetilde{H}^{(b)} + \text{FFN}\left(\widetilde{H}^{(b)}\right)\right). \tag{18}$$

The updated behavior sequence is passed to the next encoder block, while $E_{\text{st}}$ remains unchanged across blocks. Through successive self-attention and cross-attention operations, the encoder integrates behavioral dependencies and spatiotemporal context into the final representation $H^{\text{final}} \in \mathbb{R}^{B \times L \times D}$, which is subsequently used for bike status classification.

## 4.4. Status Classification and Implementation Details

### 4.4.1. Masked Mean Pooling and Classification

The final encoder output $H^{\text{final}} \in \mathbb{R}^{B \times L \times D}$ contains a representation for each observation. To obtain a fixed-dimensional representation for each bike, we apply masked mean pooling along the sequence dimension. For bike $n$, the pooled representation is computed as:

$$g_n = \frac{\sum_{i=1}^{L} m_{n,i} H_{n,i,:}^{final}}{\sum_{i=1}^{L} m_{n,i}}, \tag{19}$$

where $H_{n,i,:}^{\text{final}}$ denotes the representation of observation $i$ for bike $n$, and $m_{n,i}$ equals 1 for a valid observation and 0 for a padded position. Only valid observations contribute to the average, yielding a bike-level representation $g_n \in \mathbb{R}^D$. The pooled representation $g_n$ is passed through a linear classification layer followed by softmax to obtain the predicted class probabilities:

$$p_n = \text{Softmax}(W_{cls} g_n + b_{cls}), \tag{20}$$

where $W_{\text{cls}} \in \mathbb{R}^{2 \times D}$ and $b_{\text{cls}} \in \mathbb{R}^2$ are learnable parameters. The components $p_{n,0}$ and $p_{n,1}$ denote the predicted probabilities of the non-faulty and faulty classes, respectively. Bike $n$ is classified as faulty if $p_{n,1} \geq \tau$, where $\tau$ denotes the decision threshold.

### 4.4.2. Loss function

To account for the unequal numbers of non-faulty and faulty bikes, Mobformer is trained using class-weighted cross-entropy. As defined in Section 3.1, $y_n = 0$ denotes a non-faulty bike and $y_n = 1$ denotes a faulty bike. The loss for a mini-batch of $B$ bikes is given by:

$$\mathcal{L} = -\frac{\sum_{n=1}^{B} w_{y_n} \log(p_{n,y_n})}{\sum_{n=1}^{B} w_{y_n}}. \tag{21}$$

Here, $p_{n,y_n}$ denotes the predicted probability assigned to the true class of bike $n$, and $w_{y_n}$ is the corresponding class weight. After faulty-sample retention is applied, each class weight is calculated by dividing the total number of bikes in the training set by twice the number of bikes in that class.

### 4.4.3. Layer Normalization

Layer normalization is applied in the spatial encoding pathway and after each residual addition within the encoder blocks. For a feature vector $v \in \mathbb{R}^D$, it is defined as:

$$\text{LayerNorm}(v) = \gamma_{\text{LN}} \odot \frac{v - \mu(v)}{\sqrt{\sigma^2(v) + \epsilon}} + \beta_{\text{LN}}, \tag{22}$$

where $\mu(v)$ and $\sigma^2(v)$ denote the mean and variance across the feature dimension. The vectors $\gamma_{\text{LN}}, \beta_{\text{LN}} \in \mathbb{R}^D$ are learnable parameters, and $\epsilon$ is a small positive constant for numerical stability.

# 5. Experiments and Results Comparison

## 5.1. Data Description and Preprocessing

This study used GPS trajectories and trip records collected during September 1–14, 2021, from a bike-sharing system in Chengdu, China. The dataset included 42,000 bikes, with 38,400 labeled as non-faulty and 3,600 as faulty. Bikes were partitioned into training, validation, and test sets in a 60%:10%:30% ratio, preserving the original class proportions. The training set contained 23,040 non-faulty and 2,160 faulty bikes; the validation set contained 3,840 non-faulty and 360 faulty bikes; and the test set contained 11,520 non-faulty and 1,080 faulty bikes. Each bike appeared in only one subset, and the same bike-level partition was used for the GPS-only, trip-only, and fused-input settings. Model inputs included longitude, latitude, displacement and elapsed time between consecutive observations, usage state, and temporal features derived from timestamps. Usage state distinguished in-use from idle periods and was distinct from the bike status label. For the main experiments, we retained the most recent 200 observations for each bike with a longer operational history and padded shorter sequences to the same length. Padding masks distinguished valid observations from padded positions. Each experiment was run five times using random seeds 2022, 2023, 2024, 2025, and 2026. For each metric, we report the mean and standard deviation (STD) across the five runs. Faulty-sample retention (FSR) is the percentage of faulty training samples retained from the original training set. We evaluated four FSR levels (40%, 60%, 80%, and 100%) while retaining all non-faulty training samples at each level. The validation and test sets remained unchanged across FSR levels.

## 5.2. Baseline Models

This study evaluates the performance of the proposed model against a diverse set of baseline methods spanning four methodological categories: traditional machine learning approaches (e.g., SVM and RF), recurrent neural networks (e.g., GRU, LSTM), dedicated spatiotemporal gated networks (e.g., STGRU, STGN), as well as Transformer-based architectures (e.g., the vanilla Transformer and the trajectory-optimized Trajformer (Liang et al., 2022)).

- **SVM**: Support Vector Machine (SVM) provides a conventional classification baseline for assessing the benefits of the proposed representation-learning framework (Cortes and Vapnik, 1995).

- **RF**: Random Forest (RF) combines multiple decision trees to provide a nonlinear ensemble-learning baseline (Breiman, 2001).

- **GRU**: Gated Recurrent Unit (GRU) models sequential dependencies through gated hidden-state updates (Cho et al., 2014).

- **LSTM**: Long short-term memory (LSTM) is a widely used recurrent neural network architecture for capturing long-range temporal dependencies (Hochreiter and Schmidhuber, 1997).

- **STGRU**: The spatiotemporal GRU extends GRU with spatial convolution and time-aware gating to jointly model local spatial dependencies and temporal intervals (Liu et al., 2019).

- **STGN**: The spatiotemporal gated network (STGN) introduces spatial and temporal gates into an LSTM to model inter-observation displacement and time intervals (Zhao et al., 2019).

- **Transformer**: The vanilla Transformer employs multi-head self-attention to capture dependencies across observations and positional encoding to represent sequence order (Vaswani et al., 2017).

- **Trajformer**: Trajformer combines Continuous Point Embedding to capture spatiotemporal intervals and local context with a Squeezed Transformer Block that compresses the key–value space to reduce computational cost (Liang et al., 2022).

## 5.3. Evaluation Metrics

Model performance is evaluated using accuracy, precision, recall, F1-score, the area under the receiver operating characteristic curve (ROC-AUC), and PR-AUC, with faulty bikes treated as the positive class. True positives (TP) and true negatives (TN) denote correctly identified faulty and non-faulty bikes, respectively, while false positives (FP) and false negatives (FN) represent false alarms and missed faults.

Accuracy measures the proportion of correctly classified bikes.

$$Accuracy = \frac{TP + TN}{TP + TN + FP + FN}. \tag{23}$$

Precision measures the proportion of predicted faulty bikes that are actually faulty.

$$Precision = \frac{TP}{TP + FP}. \tag{24}$$

Recall, also referred to as the true positive rate (TPR), is defined as the proportion of faulty bikes that are correctly identified.

$$Recall = TPR = \frac{TP}{TP + FN}. \tag{25}$$

The F1-score is the harmonic mean of precision and recall.

$$F1 - score = 2 \times \frac{Precision \times Recall}{Precision + Recall}. \tag{26}$$

These four measures describe classification at a given decision threshold. The receiver operating characteristic (ROC) curve plots TPR against the false positive rate (FPR), defined as

$$FPR = \frac{FP}{FP + TN}. \tag{27}$$

To assess performance across thresholds, we calculate the area under the receiver operating characteristic curve (ROC-AUC) and the area under the precision-recall curve (PR-AUC) using the predicted probabilities of the faulty class. Given the minority of faulty bikes in the dataset, PR-AUC complements ROC-AUC by focusing on positive-class performance. In addition to predictive performance, we report the number of parameters (Params, in Mega (M)) and floating-point operations (FLOPs, in Giga (G)). FLOPs are estimated for a single forward pass of one bike sequence, counting one multiply-accumulate operation as two floating-point operations.

**Table 3.** Performance comparison of the tested models.

| *FSR* | Model | Accuracy | Precision | Recall | F1-score | ROC-AUC | PR-AUC |
| --- | --- | --- | --- | --- | --- | --- | --- |
| 40% | SVM | 0.923 ± 0.001 | 0.793 ± 0.025 | 0.145 ± 0.018 | 0.245 ± 0.026 | 0.870 ± 0.009 | 0.554 ± 0.019 |
| | RF | 0.934 ± 0.001 | **0.963 ± 0.010** | 0.239 ± 0.009 | 0.383 ± 0.012 | 0.902 ± 0.007 | 0.725 ± 0.015 |
| | GRU | 0.952 ± 0.014 | 0.761 ± 0.143 | 0.708 ± 0.050 | 0.723 ± 0.045 | 0.925 ± 0.004 | 0.797 ± 0.005 |
| | LSTM | 0.960 ± 0.003 | 0.713 ± 0.023 | **0.895 ± 0.010** | 0.794 ± 0.012 | 0.973 ± 0.004 | 0.905 ± 0.002 |
| | STGRU | 0.958 ± 0.005 | 0.699 ± 0.038 | 0.894 ± 0.016 | 0.784 ± 0.019 | 0.972 ± 0.002 | 0.904 ± 0.006 |
| | STGN | 0.959 ± 0.010 | 0.725 ± 0.085 | 0.874 ± 0.035 | 0.789 ± 0.037 | 0.972 ± 0.002 | 0.896 ± 0.005 |
| | Transformer | 0.961 ± 0.019 | 0.760 ± 0.146 | 0.865 ± 0.045 | 0.800 ± 0.069 | 0.970 ± 0.004 | 0.902 ± 0.017 |
| | Trajformer | 0.959 ± 0.012 | 0.720 ± 0.087 | 0.884 ± 0.022 | 0.790 ± 0.045 | 0.967 ± 0.004 | 0.896 ± 0.009 |
| | **Mobformer** | **0.970 ± 0.005** | 0.814 ± 0.056 | 0.854 ± 0.027 | **0.832 ± 0.018** | **0.974 ± 0.004** | **0.906 ± 0.008** |
| 60% | SVM | 0.928 ± 0.002 | 0.769 ± 0.032 | 0.221 ± 0.020 | 0.343 ± 0.025 | 0.873 ± 0.008 | 0.560 ± 0.013 |
| | RF | 0.942 ± 0.002 | **0.947 ± 0.012** | 0.347 ± 0.017 | 0.508 ± 0.019 | 0.907 ± 0.006 | 0.732 ± 0.014 |
| | GRU | 0.934 ± 0.017 | 0.600 ± 0.107 | 0.789 ± 0.029 | 0.676 ± 0.053 | 0.935 ± 0.002 | 0.813 ± 0.006 |
| | LSTM | 0.961 ± 0.007 | 0.716 ± 0.045 | **0.908 ± 0.001** | 0.800 ± 0.028 | **0.979 ± 0.001** | 0.917 ± 0.007 |
| | STGRU | 0.963 ± 0.008 | 0.732 ± 0.059 | 0.900 ± 0.012 | 0.806 ± 0.032 | 0.971 ± 0.003 | 0.918 ± 0.005 |
| | STGN | 0.959 ± 0.010 | 0.716 ± 0.085 | 0.892 ± 0.033 | 0.791 ± 0.037 | 0.975 ± 0.003 | 0.907 ± 0.009 |
| | Transformer | 0.963 ± 0.011 | 0.752 ± 0.105 | 0.883 ± 0.041 | 0.806 ± 0.042 | 0.975 ± 0.002 | 0.919 ± 0.007 |
| | Trajformer | 0.956 ± 0.027 | 0.727 ± 0.177 | 0.876 ± 0.034 | 0.784 ± 0.098 | 0.964 ± 0.005 | 0.896 ± 0.013 |
| | **Mobformer** | **0.973 ± 0.005** | 0.828 ± 0.059 | 0.878 ± 0.024 | **0.851 ± 0.021** | 0.977 ± 0.003 | **0.923 ± 0.007** |
| 80% | SVM | 0.932 ± 0.002 | 0.751 ± 0.024 | 0.308 ± 0.026 | 0.437 ± 0.027 | 0.873 ± 0.009 | 0.560 ± 0.016 |
| | RF | 0.948 ± 0.001 | **0.938 ± 0.015** | 0.425 ± 0.017 | 0.584 ± 0.016 | 0.907 ± 0.005 | 0.735 ± 0.013 |
| | GRU | 0.942 ± 0.025 | 0.670 ± 0.160 | 0.774 ± 0.057 | 0.704 ± 0.071 | 0.940 ± 0.008 | 0.827 ± 0.013 |
| | LSTM | 0.962 ± 0.007 | 0.725 ± 0.050 | 0.911 ± 0.016 | 0.807 ± 0.026 | 0.981 ± 0.003 | 0.926 ± 0.006 |
| | STGRU | 0.959 ± 0.006 | 0.702 ± 0.039 | 0.912 ± 0.007 | 0.793 ± 0.023 | 0.980 ± 0.004 | 0.925 ± 0.007 |
| | STGN | 0.957 ± 0.002 | 0.689 ± 0.011 | 0.912 ± 0.016 | 0.785 ± 0.007 | 0.978 ± 0.002 | 0.909 ± 0.009 |
| | Transformer | 0.965 ± 0.011 | 0.757 ± 0.087 | 0.892 ± 0.026 | 0.816 ± 0.044 | 0.980 ± 0.003 | 0.925 ± 0.008 |
| | Trajformer | 0.956 ± 0.022 | 0.703 ± 0.125 | 0.898 ± 0.023 | 0.785 ± 0.090 | 0.975 ± 0.002 | 0.911 ± 0.006 |
| | **Mobformer** | **0.974 ± 0.007** | 0.811 ± 0.066 | **0.915 ± 0.013** | **0.859 ± 0.031** | **0.983 ± 0.003** | **0.939 ± 0.008** |
| 100% | SVM | 0.936 ± 0.002 | 0.736 ± 0.025 | 0.399 ± 0.018 | 0.518 ± 0.019 | 0.873 ± 0.009 | 0.561 ± 0.018 |
| | RF | 0.952 ± 0.002 | **0.927 ± 0.013** | 0.474 ± 0.016 | 0.627 ± 0.015 | 0.909 ± 0.007 | 0.738 ± 0.013 |
| | GRU | 0.954 ± 0.023 | 0.753 ± 0.150 | 0.770 ± 0.049 | 0.751 ± 0.071 | 0.944 ± 0.005 | 0.838 ± 0.012 |
| | LSTM | 0.963 ± 0.006 | 0.728 ± 0.042 | 0.915 ± 0.009 | 0.810 ± 0.024 | 0.982 ± 0.002 | 0.928 ± 0.005 |
| | STGRU | 0.963 ± 0.006 | 0.723 ± 0.041 | **0.919 ± 0.010** | 0.809 ± 0.022 | 0.982 ± 0.004 | 0.928 ± 0.009 |
| | STGN | 0.962 ± 0.005 | 0.723 ± 0.043 | 0.910 ± 0.019 | 0.805 ± 0.021 | 0.980 ± 0.001 | 0.922 ± 0.005 |
| | Transformer | 0.957 ± 0.022 | 0.716 ± 0.133 | 0.904 ± 0.035 | 0.791 ± 0.075 | 0.983 ± 0.002 | 0.928 ± 0.003 |
| | Trajformer | 0.965 ± 0.007 | 0.739 ± 0.051 | 0.918 ± 0.006 | 0.818 ± 0.030 | 0.977 ± 0.002 | 0.929 ± 0.004 |
| | **Mobformer** | **0.979 ± 0.004** | 0.866 ± 0.039 | 0.898 ± 0.013 | **0.881 ± 0.020** | **0.985 ± 0.002** | **0.936 ± 0.004** |

*Note: Values are reported as mean ± STD across five runs. FSR denotes the percentage of faulty samples retained from the original training set. The best result is shown in **bold**, and the second-best result is underlined.*

## 5.4. Results Comparison

Table 3 compares Mobformer with eight baseline models across four FSR levels. Mobformer consistently achieves the highest mean accuracy, F1-score, and PR-AUC among the evaluated models. With the full training set (FSR = 100%), Mobformer outperforms Trajformer, the strongest baseline in terms of F1-score and PR-AUC, achieving 88.1% versus 81.8% and 93.6% versus 92.9%, respectively. Differences in F1-score reflect the varying trade-offs between precision and recall across models. RF achieves the highest precision (92.7%) but detects only 47.4% of faulty bikes. Conversely, LSTM, STGRU, and Trajformer achieve recall above 91%, but their precision remains below 74%, indicating that a considerable proportion of their fault predictions are incorrect. Mobformer achieves a mean precision of 86.6% while maintaining a mean recall of 89.8%, combining relatively broad fault detection with fewer false alarms than the high-recall baselines. The predominance of non-faulty bikes in the test set makes these differences less apparent in accuracy. The advantage of Mobformer in fault identification is more evident in its F1-score, which reflects the balance between precision and recall.

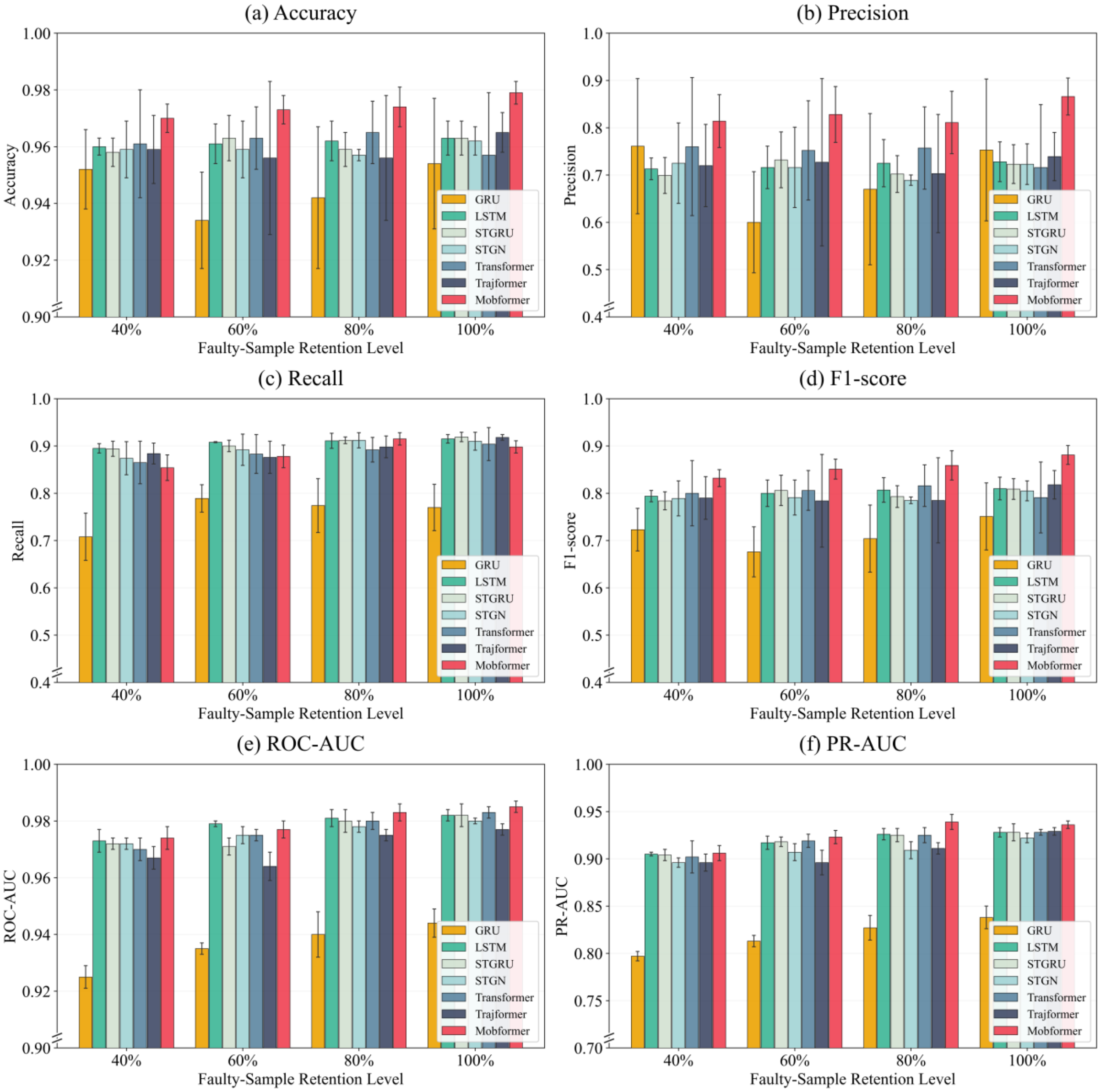

**Figure 8.** Model Performance across Faulty-Sample Retention Levels.

To examine whether this advantage persists with fewer faulty training samples, Figure 8 shows how model performance varies across four FSR levels (40%, 60%, 80%, and 100%). The bars show the means across five runs, and the error bars represent ± one standard deviation (STD). SVM and RF are omitted because of their relatively low recall and F1-scores, as reported in Table 3. Most baselines maintain relatively high recall across FSR levels, although their precision and F1-scores exhibit different trends. For example, the F1-score of LSTM increases gradually with FSR, whereas those of GRU, Transformer, and Trajformer fluctuate.

In contrast, Mobformer consistently achieves the highest mean F1-score across all four FSR levels. Even with only 40% of the faulty training samples retained, Mobformer achieves a mean F1-score of 83.2%, compared with 80.0% for Transformer, the strongest baseline on this metric, while maintaining a mean PR-AUC of 90.6%. As FSR increases, the mean F1-score of Mobformer rises to 85.1% at 60% FSR, increases further to 85.9% at 80% FSR, and reaches 88.1% with the full training set. By contrast, the PR-AUC of Mobformer continues to increase from 92.3% to 93.9% as FSR rises from 60% to 80%, before declining slightly to 93.6% with the full training set. These results indicate that Mobformer maintains its comparative advantage under limited fault supervision while continuing to benefit from additional faulty training samples.

To complement the aggregate performance metrics, Figure 9 presents the confusion matrices of the evaluated models from a single experimental run. Mobformer correctly identifies 962 faulty bikes and 11,393 non-faulty bikes, producing the fewest classification errors overall and the fewest false positives among the deep learning models. Compared with the vanilla Transformer, Mobformer reduces both false positives and false negatives. Relative to Trajformer, Mobformer reduces false positives from 272 to 127, a decrease of 53.3%, while false negatives increase from 94 to 118. When both error types are counted equally, the reduction in false positives and the increase in false negatives together result in 245 misclassifications, compared with 366 for Trajformer, representing a reduction of 33.1%. These results suggest that Mobformer’s advantage over Trajformer lies primarily in reducing false alarms while maintaining a high fault detection rate.

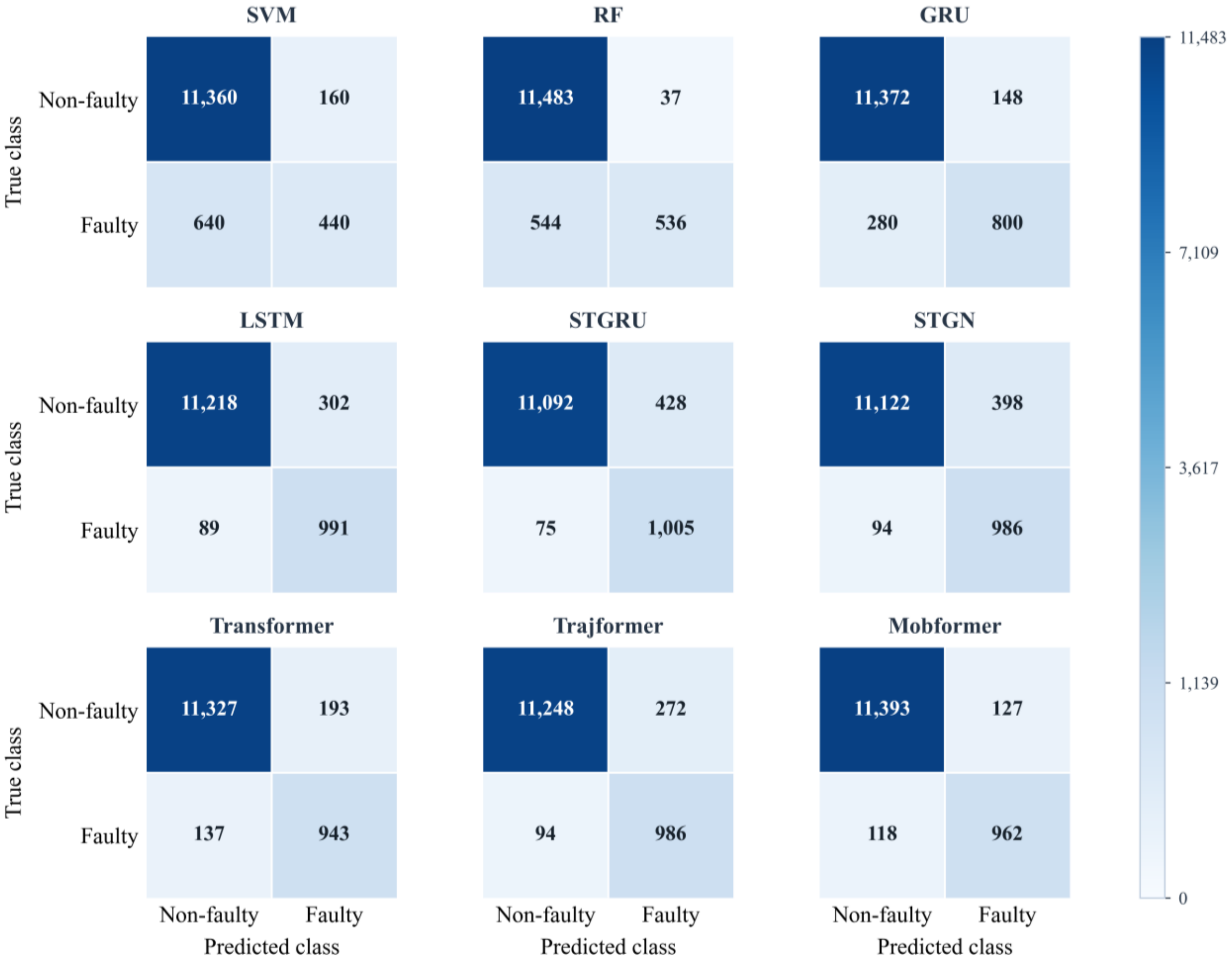

**Figure 9.** Confusion matrices of the evaluated models (FSR = 100%, random seed = 2026).

Table 4 compares the computational complexity and runtime efficiency of the evaluated models. The neural models in Table 4 have broadly comparable parameter counts. For example, Mobformer and Trajformer have 3.4417 and 3.3641 million parameters, respectively, a difference of approximately 2.3%. In terms of measured runtime, Mobformer has an average training time of 8.791 s per epoch and an inference time of 2.235 s for the complete test set, both lower than those of the conventional recurrent and enhanced spatiotemporal recurrent baselines. Although the vanilla Transformer and Trajformer execute faster, Mobformer increases training time by 11.4% and inference time by only 3.9% relative to Trajformer, while improving mean F1-score from 81.8% to 88.1% under the full training-sample setting. This comparison indicates that Mobformer achieves a higher F1-score than Trajformer with a modest increase in runtime.

**Table 4.** Computational complexity and runtime efficiency comparison.

| Model | FLOPs (G) | Params (M) | Training Time (s/epoch) | Inference Time (s) |
| --- | --- | --- | --- | --- |
| SVM | - | - | - | 12.4291 |
| RF | - | - | - | 0.1561 |
| GRU | 1.3759 | 3.4421 | 11.6845 | 2.6683 |
| LSTM | 1.3981 | 3.6875 | 13.2103 | 2.8327 |
| STGRU | 1.3551 | 3.4837 | 28.8340 | 4.2597 |
| STGN | 1.6320 | 3.5164 | 46.4012 | 6.7081 |
| Transformer | 1.4275 | 3.4683 | 4.5764 | 1.3763 |
| Trajformer | 1.5067 | 3.3641 | 7.8903 | 2.1507 |
| Mobformer | 1.6193 | 3.4417 | 8.7910 | 2.2350 |

*Note: Training time is calculated as the total training-stage runtime, including validation and checkpointing overhead, divided by the number of completed epochs. Inference time denotes the total time required to generate predictions for the complete test set, excluding prior data preprocessing. “—” indicates that the corresponding measure is not reported or is not applicable.*

## 5.5. Ablation Studies

### 5.5.1. Effects of Different Input Data Sources

To assess the individual and combined contributions of GPS trajectories and trip records, we compare the evaluated models under three input settings: GPS-only, trip-only, and fused inputs. We use the same bike-level data partitions and evaluation protocol across all three settings. In the GPS-only setting, all models receive only GPS coordinates, timestamps, and features derived from them. In this setting, Mobformer replaces its usage-conditioned dynamic convolution kernel with a learned convolution kernel that does not use bike usage state. In the trip-only setting, operational sequences are constructed from trip origins and destinations. Displacement, elapsed time, and usage states are derived exclusively from trip records.

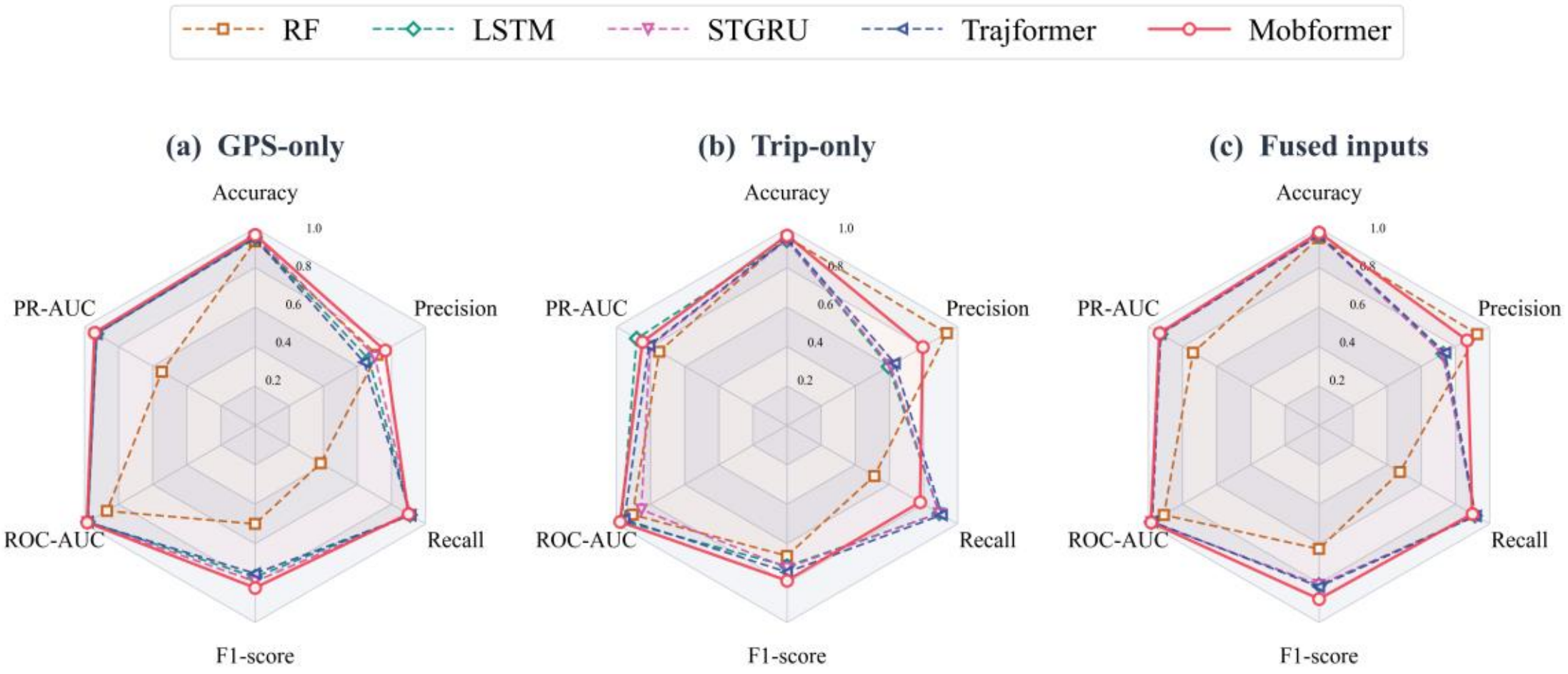

**Figure 10.** Performance comparison of Mobformer and representative baselines under different input settings.

Figure 10 compares Mobformer with four representative baselines, one from each model category, under the GPS-only, trip-only, and fused-input settings. Across these settings, variations in precision, recall, and F1-score are more pronounced than those in accuracy and ROC-AUC. RF achieves higher precision than Mobformer with trip-only and fused inputs but consistently exhibits substantially lower recall. LSTM, STGRU, and Trajformer generally maintain high recall, although their lower precision limits their F1-scores. For Mobformer, GPS-only inputs yield higher recall and F1-score than trip-only inputs, whereas trip-only inputs provide higher precision. With fused inputs, Mobformer achieves higher precision than with GPS-only inputs and higher recall than with trip-only inputs, resulting in its highest F1-score across the three settings. These findings suggest that GPS-derived movement observations and trip-based usage information provide complementary evidence for bike status identification.

### 5.5.2. Effects of Different Modules

To evaluate the contributions of the key components of Mobformer, we conduct ablation experiments on behavior encoding, spatiotemporal context integration, padding masks, and class weighting. Each variant is trained separately using the full training set (FSR = 100%) and evaluated under the same protocol. All other model components and training settings remain unchanged. The variants are defined as follows:

- **w/o Movement-Usage Interaction (MUI)**: A fixed convolution kernel learned during training replaces the dynamic kernel generated from usage states. The local window and movement inputs stay the same.
- **w/o Spatial Encoding**: Spatial representations are set to zero before spatiotemporal feature fusion, while temporal encoding and the fusion architecture are retained.
- **w/o Temporal Encoding**: The temporal encoding output is set to zero before fusion with the spatial representation. Elapsed time between observations remains a movement input.
- **w/o Cross-Attention**: The encoder omits cross-attention and retains self-attention over the behavior sequence and the feed-forward network.
- **w/o Padding Mask:** Disabling the padding masks allows padded positions to participate in local interaction modeling, attention, and sequence pooling.
- **w/o Class Weighting**: Class-weighted cross-entropy is replaced with standard cross-entropy, while the model architecture remains unchanged.

**Table 5.** Ablation results for Mobformer components and training settings.

| Variant | Accuracy | Precision | Recall | F1-score | ROC-AUC | PR-AUC |
| --- | --- | --- | --- | --- | --- | --- |
| w/o MUI Encoding | 0.968 ± 0.015 | 0.814 ± 0.142 | 0.859 ± 0.022 | 0.829 ± 0.063 | 0.973 ± 0.002 | 0.913 ± 0.009 |
| w/o Spatial Encoding | 0.965 ± 0.019 | 0.757 ± 0.128 | 0.925 ± 0.019 | 0.827 ± 0.074 | 0.986 ± 0.002 | 0.947 ± 0.009 |
| w/o Temporal Encoding | 0.970 ± 0.007 | 0.781 ± 0.059 | 0.915 ± 0.013 | 0.841 ± 0.030 | 0.983 ± 0.003 | 0.939 ± 0.008 |
| w/o Cross-Attention | 0.951 ± 0.024 | 0.707 ± 0.163 | 0.867 ± 0.064 | 0.764 ± 0.077 | 0.970 ± 0.006 | 0.889 ± 0.012 |
| w/o Padding Mask | 0.973 ± 0.004 | 0.833 ± 0.043 | 0.861 ± 0.015 | 0.846 ± 0.017 | 0.977 ± 0.002 | 0.916 ± 0.006 |
| w/o Class Weighting | 0.946 ± 0.006 | 0.629 ± 0.038 | 0.901 ± 0.010 | 0.741 ± 0.022 | 0.971 ± 0.004 | 0.896 ± 0.009 |
| Full model | 0.979 ± 0.004 | 0.866 ± 0.039 | 0.898 ± 0.013 | 0.881 ± 0.020 | 0.985 ± 0.002 | 0.936 ± 0.004 |

*Note: Values are reported as mean ± STD across five runs.*

Table 5 reports the ablation results for Mobformer. Without MUI encoding, the mean F1-score decreases from 88.1% to 82.9%, and PR-AUC declines from 93.6% to 91.3%. Precision and recall also fall to 81.4% and 85.9%, respectively. In this variant, a static convolution kernel replaces the usage-conditioned dynamic kernel, with the local window and movement inputs unchanged. These results suggest that aggregating displacement and elapsed time according to local usage patterns helps distinguish faulty from non-faulty bikes.

Beyond local movement patterns, spatial and temporal context also contributes to bike status identification. Removing spatial or temporal encoding reduces the mean F1-score to 82.7% and 84.1%, respectively. The latter decline suggests that time-of-day and day-type information provides additional value beyond the elapsed time between consecutive observations. Both variants exhibit higher recall but lower precision than the full model, yet achieve slightly higher mean PR-AUC values of 94.7% and 93.9%, respectively. In contrast, removing cross-attention leads to substantial declines in both F1-score and PR-AUC, which fall to 76.4% and 88.9%, respectively. Retaining self-attention but removing cross-attention severs the spatiotemporal context pathway into the encoder, and the resulting performance drop underscores the need to incorporate such context into behavior representations.

Disabling padding masks reduces both precision and recall, with the mean F1-score falling to 84.6% and PR-AUC to 91.6%. This decline suggests that padded positions can interfere with representation learning and aggregation when operational histories vary in length. At the training stage, replacing class-weighted cross-entropy with standard cross-entropy leads to the largest decrease in mean F1-score among all ablation variants, from 88.1% to 74.1%. PR-AUC also declines to 89.6%. Precision decreases from 86.6% to 62.9%, whereas recall remains nearly unchanged at 90.1%. These results suggest that class weighting helps reduce false alarms without substantially compromising fault recall under the observed class imbalance. Overall, these findings support Mobformer’s behavior-guided approach to spatiotemporal representation learning and highlight the importance of accounting for variable sequence lengths and class imbalance.

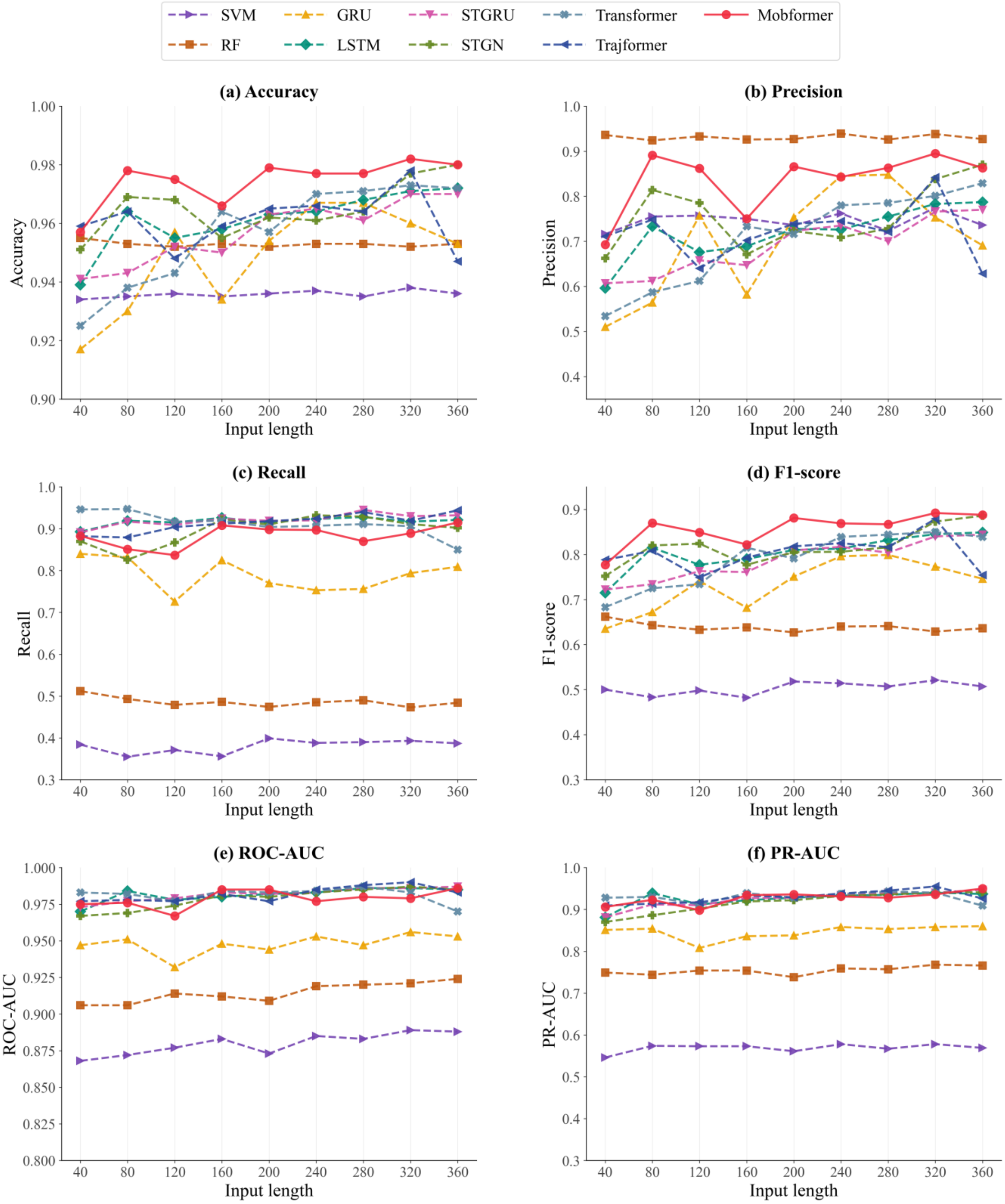

**Figure 11.** Performance comparison of evaluated models under varying input lengths.

## 5.6. Parameter Analysis

### 5.6.1. Effects of Input Length

Bike operational histories vary substantially in length because of differences in observation availability and sampling frequency. For each input length, longer sequences are truncated to retain the most recent observations, while shorter sequences are padded accordingly. This creates a trade-off: a shorter input length may exclude informative observations, whereas a longer input length requires more padding for shorter histories and increases computational costs. Even when padded positions are masked, longer inputs do not necessarily provide more information relevant to bike status. We therefore investigate the effect of input length on shared bike status identification with input lengths of 40, 80, 120, 160, 200, 240, 280, 320, and 360 observations. Figure 11 reports performance on the test set across the evaluated input lengths.

Figure 11 shows that the effect of input length differs across models and evaluation metrics. GRU and LSTM generally improve in precision and F1-score as input length increases, whereas SVM and RF show relatively little change in F1-score and consistently low fault recall. The spatiotemporal gated and Transformer-based baselines show more pronounced fluctuations, indicating that increasing input length does not consistently improve their performance. Several models maintain high recall across input lengths, but lower precision limits their F1-scores, highlighting the need to consider both missed faults and false alarms when assessing the value of longer sequences.

Mobformer consistently maintains a competitive precision-recall balance across the tested input lengths, although longer inputs do not consistently improve its performance. Increasing the input length from 40 to 80 observations raises the F1-score from approximately 78% to 87%, mainly through higher precision rather than increased recall. Further increases produce fluctuations in precision and F1-score, while recall shows no consistent upward trend. ROC-AUC and PR-AUC vary less, indicating that input length has a more pronounced effect on classification performance at the evaluated threshold than on performance across thresholds. Despite these fluctuations, Mobformer achieves higher F1-scores than most baselines across the tested range. These results suggest that additional observations do not necessarily translate into better status identification and that relatively short inputs can already support effective classification.

### 5.6.2. Effects of Model Hyperparameters

We examine the sensitivity of Mobformer to three hyperparameters that control local interaction modeling and representation capacity: MUI window size, encoder depth, and hidden dimension. The MUI window size determines the local neighborhood used to construct movement-usage representations, while encoder depth and hidden dimension specify the number of stacked encoder blocks and the dimensionality of the learned representations, respectively. The evaluated settings include window sizes of 3, 5, 7, 9, 11, and 13; encoder depths of 1–4 layers; and hidden dimensions of 64, 128, 256, and 512. Each hyperparameter is varied one at a time while all other settings are held fixed. Figure 12 reports precision, recall, F1-score, and PR-AUC on the test set across the evaluated MUI window sizes, encoder depths, and hidden dimensions. Accuracy and ROC-AUC are omitted from the figure because they exhibit comparatively limited variation across the evaluated settings, with accuracy particularly influenced by the large proportion of non-faulty bikes.

Figure 12 shows that increasing the MUI window size does not consistently improve performance. A window size of 9 yields the highest precision, F1-score, and PR-AUC, whereas a window size of 3 yields the highest recall. This distinction indicates that increasing the local context primarily benefits the balance between fault detection and false alarms rather than consistently improving recall. Smaller windows capture less local usage context, but extending the window beyond 9 yields no further improvement in F1-score or PR-AUC. Encoder depth also affects the balance between precision and recall. Three blocks yield the highest precision and F1-score, whereas four blocks yield the highest recall but substantially lower precision, resulting in an F1-score of approximately 81.2%. A deeper encoder therefore does not necessarily improve identification performance. PR-AUC varies little across depths, ranging from approximately 93.3% to 93.6%, suggesting that depth affects the precision-recall balance at the evaluated threshold more than ranking performance across thresholds.

A similar pattern emerges for the hidden dimension: increasing representation capacity does not consistently improve performance. A hidden dimension of 256 yields the highest precision, recall, F1-score, and PR-AUC. Increasing the dimension to 512 reduces all four metrics, indicating that a larger hidden dimension does not necessarily improve status identification. These results complement the ablation findings, supporting Mobformer’s combination of local movement-usage encoding and contextual integration, with strong performance achieved at a moderate window size and model capacity.

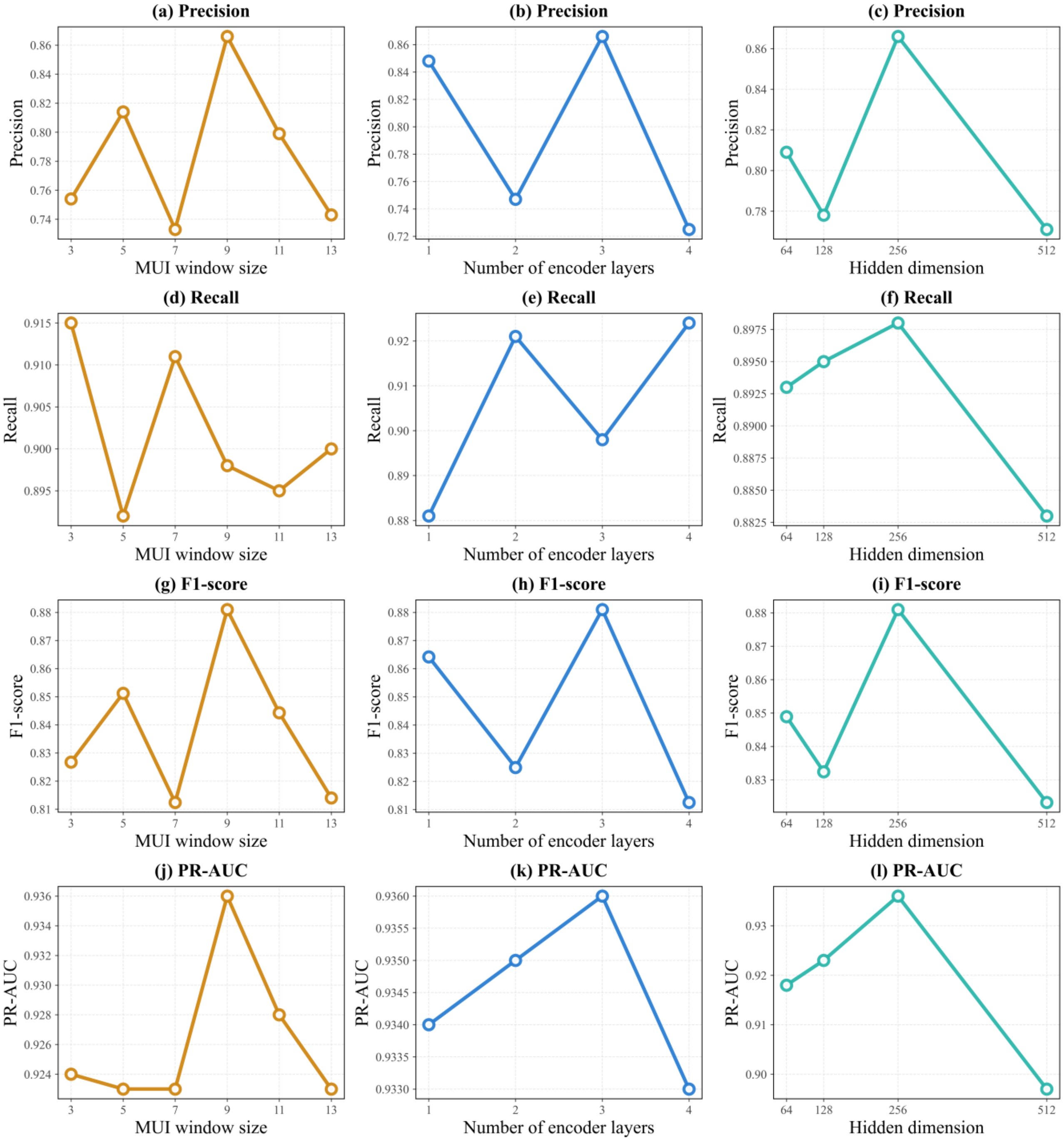

**Figure 12.** Sensitivity of Mobformer performance to MUI window size, encoder depth, and hidden dimension.

# 6. Conclusion

This study investigates shared bike status identification from GPS trajectories and trip records, with particular emphasis on the relationship between observed movement and bike usage state. Exploratory analysis reveals differences in usage intensity and spatiotemporal characteristics between faulty and non-faulty bikes, although substantial overlap across individual indicators suggests limited discrimination based on any single feature. Motivated by these findings, we develop Mobformer to capture local movement-usage interactions and spatiotemporal dependencies across bike operational histories. Usage-conditioned dynamic convolution aggregates displacement and elapsed-time features according to local usage patterns, while behavior-guided cross-attention integrates spatial and temporal context into the resulting behavior representations. Padding masks and class-weighted training further address variable sequence lengths and class imbalance, respectively.

Experiments on a dataset of 42,000 shared bikes in Chengdu show that Mobformer outperforms all eight baselines in mean F1-score and PR-AUC across the four evaluated faulty-sample retention levels. With the full training set, Mobformer achieves a mean F1-score of 88.1% and a mean PR-AUC of 93.6%, combining high fault recall with fewer false alarms than the high-recall baselines. Even when only 40% of the faulty training samples are retained, the corresponding values reach 83.2% and 90.6%, respectively. Data-source comparisons indicate the complementary value of GPS trajectories and trip records, while ablation studies further demonstrate the benefits of conditioning movement aggregation on usage patterns and integrating spatiotemporal context into behavior representations. Overall, these findings support mobility behavior-guided representation learning for bike status identification under class imbalance, with potential applications in prioritizing bikes for inspection and maintenance.

Several limitations warrant further investigation. First, the evaluation is based on two weeks of data from a single bike-sharing system in Chengdu. Future studies should assess generalization across cities, seasons, and bike-sharing systems with different usage patterns and sampling frequencies. Second, the available binary labels contain no information on fault type, severity, or onset time. The present study is therefore limited to bike-level status identification and does not address the diagnosis or early prediction of specific failures. Linking operational records with timestamped inspection and repair histories could support fault-specific diagnosis and the development of early warning models. Finally, offline classification results alone cannot establish the operational benefits of Mobformer. Given the different costs of missed faults and false alarms, future work should examine how classification thresholds can be adjusted to account for inspection capacity and maintenance priorities. Integrating bike status estimates into inspection, retrieval, and rebalancing decisions would also enable field evaluations of maintenance efficiency and service availability.

# Appendix A. Model Hyperparameter Settings

Table A1 summarizes the hyperparameter settings used for Mobformer and the baseline models, including training configurations and architecture-specific parameters. These settings are provided to support reproducibility of the experimental comparisons.

**Table A1.** Hyperparameter settings for Mobformer and the baseline models.

| Model | Maximum Epochs | Batch size | Learning Rate | Hidden Dimension | Optimizer | Attention heads | Patience | Model-specific hyperparameters |
| --- | --- | --- | --- | --- | --- | --- | --- | --- |
| SVM | - | - | - | - | - | - | - | Kernel = RBF;<br>gamma = scale |
| RF | - | - | - | - | - | - | - | Trees = 500;<br>maximum depth = unlimited |
| GRU | 200 | 32 | 0.001 | 256 | AdamW | - | 10 | Recurrent layers = 3;<br>bidirectional = enabled |
| LSTM | 200 | 32 | 0.001 | 256 | AdamW | - | 10 | Recurrent layers = 3;<br>bidirectional = enabled |
| STGRU | 200 | 32 | 0.001 | 256 | AdamW | - | 10 | Recurrent layers = 2;<br>embedding dimension = 16;<br>segment length = 10 |
| STGN | 200 | 32 | 0.001 | 256 | AdamW | - | 10 | Recurrent layers = 3 |
| Transformer | 200 | 32 | 0.001 | 256 | AdamW | 8 | 10 | Encoder blocks = 4;<br>feed-forward dimension = 1024 |
| Trajformer | 200 | 32 | 0.001 | 256 | AdamW | 8 | 10 | Encoder blocks = 4;<br>local window = 7;<br>feed-forward dimension = 1024 |
| Mobformer | 200 | 32 | 0.001 | 256 | AdamW | 8 | 10 | MUI window = 9;<br>encoder blocks = 3;<br>feed-forward dimension = 1024 |

*Note: “—” indicates that the parameter is not applicable to the corresponding model. Early stopping monitored validation PR-AUC, and the checkpoint with the highest validation PR-AUC was selected for testing.*